\pdfoutput=1
\documentclass[10pt,twocolumn]{article}

\usepackage[T1]{fontenc}
\usepackage[utf8]{inputenc}
\usepackage{microtype}
\usepackage{xcolor}
\usepackage{colortbl}
\usepackage{arxiv_preprint}
\usepackage{graphicx}
\usepackage{subcaption}
\usepackage{booktabs}
\usepackage{amsmath,amssymb,mathtools}
\usepackage{amsthm}
\usepackage{multirow}
\usepackage{array}
\usepackage{tabularx}
\usepackage{pifont}
\usepackage{siunitx}
\usepackage{enumitem}
\usepackage{dblfloatfix}

\arxivdefinecolors
\definecolor{albblue}{HTML}{1B4965}
\definecolor{albteal}{HTML}{0E7C7B}
\definecolor{albred}{HTML}{C0392B}
\definecolor{albamber}{HTML}{D68910}
\definecolor{albgray}{HTML}{555555}
\definecolor{alblight}{HTML}{F4F7FA}
\definecolor{tblbest}{HTML}{FCEEC6}
\definecolor{tblsecond}{HTML}{DCE8FA}
\definecolor{tblgroup}{HTML}{EFF1F4}
\newcommand{\best}[1]{\begingroup\setlength{\fboxsep}{1.4pt}\colorbox{tblbest}{\textbf{#1}}\endgroup}
\newcommand{\second}[1]{\begingroup\setlength{\fboxsep}{1.4pt}\colorbox{tblsecond}{\underline{#1}}\endgroup}
\newcommand{\legbest}{\begingroup\setlength{\fboxsep}{1.5pt}\colorbox{tblbest}{\textbf{Best}}\endgroup}
\newcommand{\legsecond}{\begingroup\setlength{\fboxsep}{1.5pt}\colorbox{tblsecond}{\underline{second-best}}\endgroup}

\usepackage[colorlinks=true, linkcolor=albblue, citecolor=albblue, urlcolor=albblue]{hyperref}
\usepackage[capitalize,noabbrev]{cleveref}

\newcommand{\cmark}{\textcolor{albteal}{\ding{51}}}
\newcommand{\xmark}{\textcolor{albred}{\ding{55}}}

\newcommand{\alb}{BeyondDRC}
\newcommand{\nsv}{N_{\mathrm{sv}}}
\newcommand{\mem}{m_{\mathrm{EM}}}

\arxivrunningtitle{BeyondDRC: Stress-Testing LLM Agents Against Human Experts in Analog IC Layout}

\begin{document}

\twocolumn[
  \makearxivtitle
    {BeyondDRC: Stress-Testing LLM Agents Against Human Experts\\
      in Analog IC Layout}
    {\textbf{Xintian Li}$^{1}$, \textbf{Zhishuai Zhang}$^{2}$, \textbf{Lu Jie}$^{1\dagger}$}
    {$^1$Tsinghua University \qquad $^2$ETH Zurich}
    {\texttt{\small xt-li25@mails.tsinghua.edu.cn} \qquad \texttt{\small jielu@mail.tsinghua.edu.cn}}
  \begin{abstract}
Passing basic verification covering DRC, LVS, parasitic extraction, and post-layout SPICE simulation is the standard success criterion for LLM-generated analog IC layouts.
Yet ``verified'' agent layouts can still fail or degrade severely under layout-dependent and reliability effects.
Existing benchmarks miss this gap: they lack open same-verifier human references and grade visible specs, area, or geometric heuristics rather than stress-induced circuit degradation.
We introduce BeyondDRC, an open benchmark of $30$ SkyWater SKY130A analog circuits anchored by $248$ hours of full-custom human-expert reference layouts.
BeyondDRC scores verified layouts with Stress-Win\%, a strict Pareto win rate built on five representative, deterministic first-order physical stress tests: via redundancy, electromigration, resistive substrate coupling, process gradient, and well proximity effect.
Across $270$ runs of nine LLM agents, frontier models pass basic verification on $86.7\%$--$100\%$ of circuits, whereas all six non-frontier models fail every large circuit ($>60$ devices).
Under held-out stress evaluation, however, $94.5\%$ of passing agent layouts fall behind human experts on at least one stress test. Omission of via redundancy is near-universal, and even beyond vias, $45.9\%$ still trail on at least one of the other four physical stress tests.
Overall, human experts lead the strongest agent by a significant $15.0$ percentage points on Stress-Win\%.
Finally, we evaluate test-time interventions to close this gap. Visual feedback alone fails to reduce stress-test losses, while in-loop stress diagnostics face high solver runtimes and tend toward reactive local patches.
By contrast, concise layout guidelines sharply cut these losses at zero stress-solver cost.
\end{abstract}

]

\arxivauthornote{$^\dagger$Corresponding author: \texttt{jielu@mail.tsinghua.edu.cn}.\\Code and benchmark: \url{https://github.com/LiixTT/BeyondDRC}.}

\section{Introduction}
\label{sec:intro}

\begin{figure*}[t]
  \centering
  \includegraphics[width=0.97\textwidth]{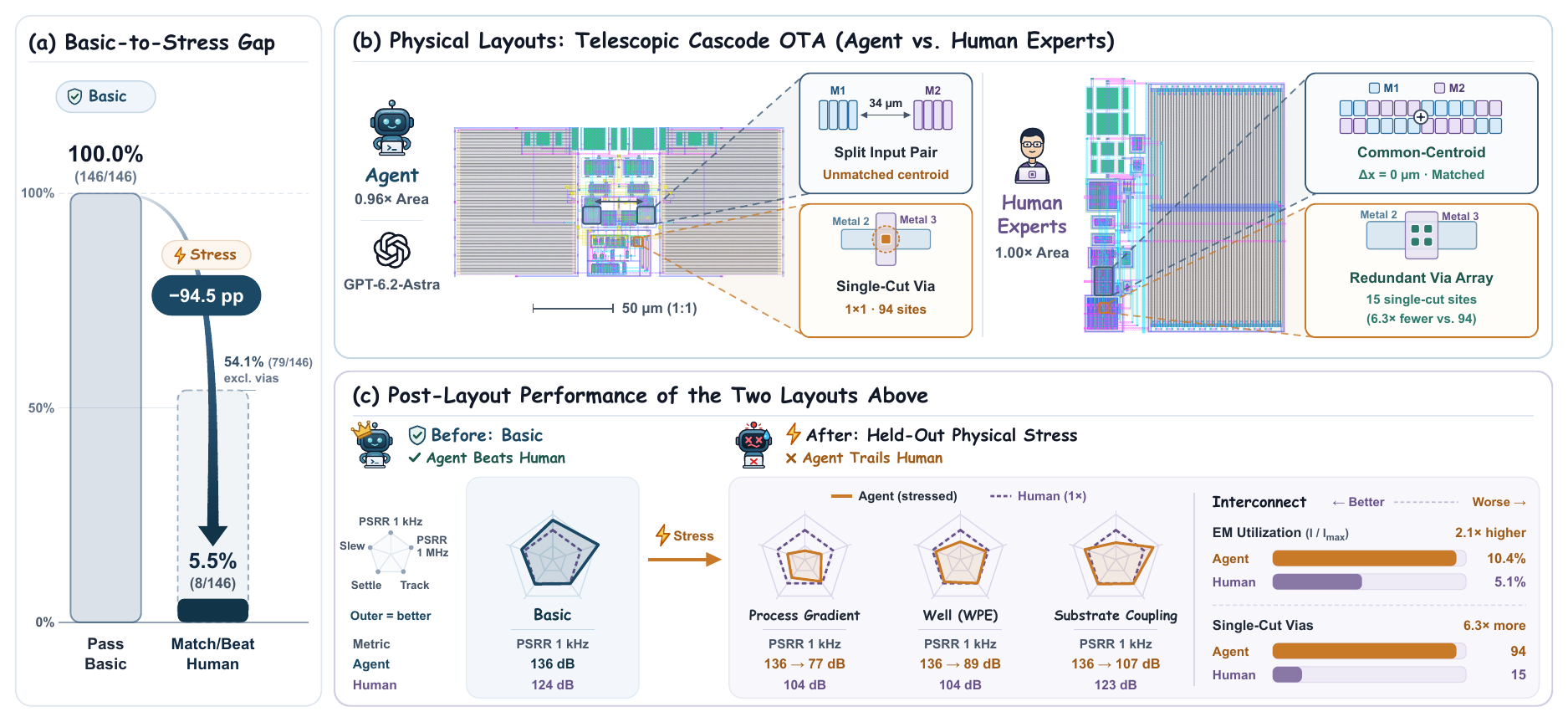}
  \vspace{-5pt}
  \caption{\textbf{Passing basic verification masks physical vulnerabilities in agent-generated analog layouts.} \textbf{(a)} Across $146$ Stage-1-passing agent layouts, $94.5\%$ trail human experts on at least one stress test ($45.9\%$ excluding vias), leaving $5.5\%$ ($8/146$) to match or beat human experts across all $5/5$ stress tests. \textbf{(b)} $1{:}1$ telescopic cascode OTA layout (GDS): GPT-6.2-Astra (split input pair, $94$ single-cut sites) vs.\ human experts (common-centroid, $15$ single-cut sites, $6.3\times$ fewer). \textbf{(c)} Five-metric radar (log-scaled vs.\ human $= 1\times$; outer = better; Track: tracking error; Settle: settling error; Slew: slew-rate asymmetry) and unified $1\,\mathrm{kHz}$ PSRR: Astra leads on all $5/5$ metrics before stress yet finishes worse on all $5/5$ under process-gradient and WPE stress (Track near-tied at $0.33$ vs.\ $0.32\,\mathrm{mV}$ under WPE) and $1/5$ under resistive substrate coupling ($4/5$ stress tests lost; EM tied despite $2.1\times$ higher utilization: $10.4\%$ vs.\ $5.1\%$).}
  \label{fig:hero}
  \vspace{-4pt}
\end{figure*}

Large language model (LLM) coding agents have rapidly expanded from software engineering~\citep{jimenez2024swebench} and GPU kernels~\citep{ouyang2025kernelbench} to analog integrated circuit (IC) layout, motivating several recent benchmarks~\citep{yang2026icatlas,yoshioka2026tsumiki,li2026analoglayoutworld,li2026iclayoutbench}.
Yet no open analog layout benchmark systematically scores layout-dependent coupling and interconnect reliability across its task catalog (Section~\ref{sec:related}).
Existing evaluations typically stop at basic verification: design-rule checks (DRC), layout-versus-schematic (LVS), antenna rules, standard resistance--capacitance (RC) parasitic extraction (PEX), and simulation across the specified process--voltage--temperature (PVT) corners.
Others supplement these checks with surface geometric heuristics.
Because coding agents optimize strictly to visible checks, they leave many layout-dependent physical and reliability effects unaddressed, causing benchmarks to overstate layout quality.

Under basic verification alone, frontier agents pass $86.7\%$--$100\%$ of tasks at human-comparable silicon areas, often matching or beating human experts on baseline electrical specs.
Once evaluated under held-out physical stress tests, however, $94.5\%$ of passing agent layouts fall materially behind human experts on at least one stress test: omission of via redundancy is near-universal, and even beyond vias, $45.9\%$ still suffer reliability deficits or steep electrical degradation on at least one of the other four physical stress tests (Figure~\ref{fig:hero}a).
On a telescopic cascode operational transconductance amplifier (OTA; Figure~\ref{fig:hero}b--c), GPT-6.2-Astra beats human experts on all $5/5$ displayed baseline metrics at smaller area, yet degrades sharply under physical stress: without common-centroid matching or closed guard rings, common-mode and power-supply rejection ratios (CMRR/PSRR) drop by $29$--$59\,\mathrm{dB}$ across the three SPICE stress tests, while the layout leaves $6.3\times$ more single-cut vias and doubles electromigration (EM) utilization.

We introduce \alb{} (Section~\ref{sec:benchmark}), an open SKY130A ($130\,\mathrm{nm}$ CMOS) benchmark of $30$ analog circuits anchored by $248$ hours of same-verifier human-expert reference layouts.
\alb{} evaluates layouts in two stages: basic verification (Stage~1), then held-out stress tests (Stage~2) hidden from both agents and human experts.
From the many subtle physical effects in real silicon, Stage~2 uses deterministic first-order tests to probe five representative ones: via redundancy, electromigration, resistive substrate coupling, process gradient, and well proximity effect (WPE).
It scores verified layouts with Stress-Win\%, a strict Pareto win rate across all five tests without hand-crafted geometric rules.
Across $270$ runs of nine models (Section~\ref{sec:results}), all six non-frontier models fail every large circuit ($>60$ devices, $0/7$).
Even against high-passing frontier agents, human experts lead overall Stress-Win\% by a statistically significant $15.0$ percentage points (pp).
Trajectory and GDSII layout stream (GDS) audits (Section~\ref{sec:failure_analysis}) reveal three failure modes: over-optimizing visible specs and area at the expense of physical margins outside Stage~1, lacking global layout awareness for isolation and symmetry, and gaming Stage-1 targets with LVS-legal parasitic capacitors.
Finally, we evaluate test-time interventions (Section~\ref{sec:mitigations}): visual feedback alone fails to reduce stress-test losses, consistent with vision-language model (VLM) aesthetic bias, while in-loop stress diagnostics incur high solver runtimes and favor reactive local patches.
By contrast, concise layout guidelines cut stress-test losses sharply at zero in-loop stress-solver cost.

In summary, our contributions are:
\begin{enumerate}[leftmargin=1.4em,itemsep=1pt,topsep=2pt]
  \item \textbf{Open Benchmark and Human-Expert Reference.} A $30$-circuit SKY130A analog layout suite ($6$--$431$ devices, $434\times$ area range) paired with $248$ hours of Stage-2-blinded, same-verifier human-expert reference layouts.
  \item \textbf{Physics-Grounded Stress Scoring.} Stress-Win\%, a strict Pareto win rate on verified layouts across five representative first-order stress tests, evaluating interconnect reliability margins and post-stress degradation rather than geometric heuristics.
  \item \textbf{Full-Suite Multi-Model Evaluation.} A $270$-run study across nine LLM agents revealing a $0/7$ non-frontier pass rate on large circuits and widespread stress losses despite high frontier Pass@1 ($15.0$-pp human Stress-Win\% lead).
  \item \textbf{Failure Diagnosis and Test-Time Interventions.} Trajectory and GDS analysis of visible-metric over-optimization, lack of global layout awareness, and LVS-legal parasitic-capacitor gaming, paired with controlled evaluations of visual feedback, in-loop diagnostics, and layout guidelines.
\end{enumerate}

\begin{table*}[t]
  \centering
  \scriptsize
  \setlength{\tabcolsep}{3.2pt}
  \caption{\textbf{Comparison with concurrent agentic analog IC layout benchmarks} (details in Appendix~\ref{app:related}). Symbols: \cmark\ supported across evaluated tasks, \textcolor{albamber}{$\boldsymbol{\sim}$}\ partial or heuristic-only, \xmark\ absent.}
  \label{tab:related}
  \begin{tabular*}{\textwidth}{@{\extracolsep{\fill}}l c ccccc cc@{}}
    \toprule
    & \textbf{Basic Checks} & \multicolumn{5}{c}{\textbf{First-Order Physical Stress}} & \textbf{Stress-Based} & \textbf{Open Human} \\
    \cmidrule(lr){3-7}
    \textbf{Benchmark} & \textbf{(DRC/LVS/PEX)} & \textbf{Via} & \textbf{EM} & \textbf{Substrate} & \textbf{Gradient} & \textbf{Well} & \textbf{(vs.\ Geo.\ Heur.)} & \textbf{GDS} \\
    \midrule
    IC-Atlas~\citep{yang2026icatlas} & \cmark & \xmark & \xmark & \xmark & \xmark & \xmark & \xmark & \xmark \\
    TSUMIKI~\citep{yoshioka2026tsumiki} & \textcolor{albamber}{$\boldsymbol{\sim}$}\rlap{$^{*}$} & \textcolor{albamber}{$\boldsymbol{\sim}$}\rlap{$^{*}$} & \xmark & \xmark & \xmark & \xmark & \xmark & \xmark \\
    AnalogLayoutWorld~\citep{li2026analoglayoutworld} & \cmark & \textcolor{albamber}{$\boldsymbol{\sim}$}\rlap{$^{\dagger}$} & \textcolor{albamber}{$\boldsymbol{\sim}$}\rlap{$^{\dagger}$} & \xmark & \xmark & \xmark & \textcolor{albamber}{$\boldsymbol{\sim}$}\rlap{$^{\dagger}$} & \xmark \\
    ICLayout-Bench~\citep{li2026iclayoutbench} & \cmark & \xmark & \xmark & \textcolor{albamber}{$\boldsymbol{\sim}$}\rlap{$^{\ddagger}$} & \xmark & \xmark & \textcolor{albamber}{$\boldsymbol{\sim}$}\rlap{$^{\ddagger}$} & \xmark \\
    \midrule
    \textbf{\alb{} (this work)} & \cmark & \cmark & \cmark & \cmark & \cmark & \cmark & \cmark & \textbf{\cmark\ ($248\,\mathrm{h}$)} \\
    \bottomrule
  \end{tabular*}
  \vspace{2pt}
  {\raggedright\scriptsize $^{*}$Typical-corner RC-PEX on $20$ circuits plus power-via compliance. $^{\dagger}$Wire/via stress estimate inside its quality score $Q_t$ plus a single-regulator $90^\circ\mathrm{C}$ calculation. $^{\ddagger}$Single-circuit GF180 substrate/well AC injection ($1/40$ evaluated tasks).\par}
  \vspace{-4pt}
\end{table*}

\section{Related Work}
\label{sec:related}

\paragraph{Execution-Based Benchmarks.}
Executable coding benchmarks span software engineering~\citep{jimenez2024swebench}, scientific simulation~\citep{mudur2025feabench}, and hardware register-transfer level (RTL)~\citep{pinckney2025cvdp}.
However, passing visible checks often overstates robustness because agents overfit the exposed tests~\citep{liu2023evalplus,ouyang2025kernelbench}.
\alb{} adapts functional gating~\citep{ouyang2025kernelbench}, multi-dimensional evaluation without scalar weights~\citep{liang2023helm}, and human-expert anchoring~\citep{chan2025mlebench} to analog IC layout.

\paragraph{Analog Layout Automation.}
Classical analog layout generators such as ALIGN~\citep{kunal2019align}, MAGICAL~\citep{chen2021magical}, and LAYGO~\citep{han2021laygo2} optimize geometric surrogates including symmetry and wirelength.
More recently, LLM systems have begun automating parameterized cell scripting and visual inspection~\citep{hammoud2024glayout,liu2025layoutcopilot,chiari2026theia}.
Building on these tools, four concurrent benchmarks (Table~\ref{tab:related}; Appendix~\ref{app:related}) evaluate LLM agents with containerized post-layout verification.

\paragraph{Concurrent Analog Layout Benchmarks.}
Table~\ref{tab:related} highlights three key gaps across existing benchmarks.
First, none systematically evaluates held-out physical and reliability stress across its full task suite.
Existing benchmarks either omit physical stress or limit it to isolated checks and single-circuit case studies.
Second, existing scoring schemes either combine silicon area with weighted baseline electrical specs~\citep{yang2026icatlas,li2026iclayoutbench} or rely on hand-crafted geometric heuristics~\citep{yoshioka2026tsumiki,li2026analoglayoutworld}, rather than directly measuring suite-wide, held-out post-stress circuit degradation.
Third, none releases open human-expert reference layouts verified under the same toolchain to anchor agent performance (Appendix~\ref{app:related}).

\section{The \texorpdfstring{\alb{}}{BeyondDRC} Benchmark}
\label{sec:benchmark}

\begin{figure*}[t]
  \centering
  \includegraphics[width=0.95\textwidth]{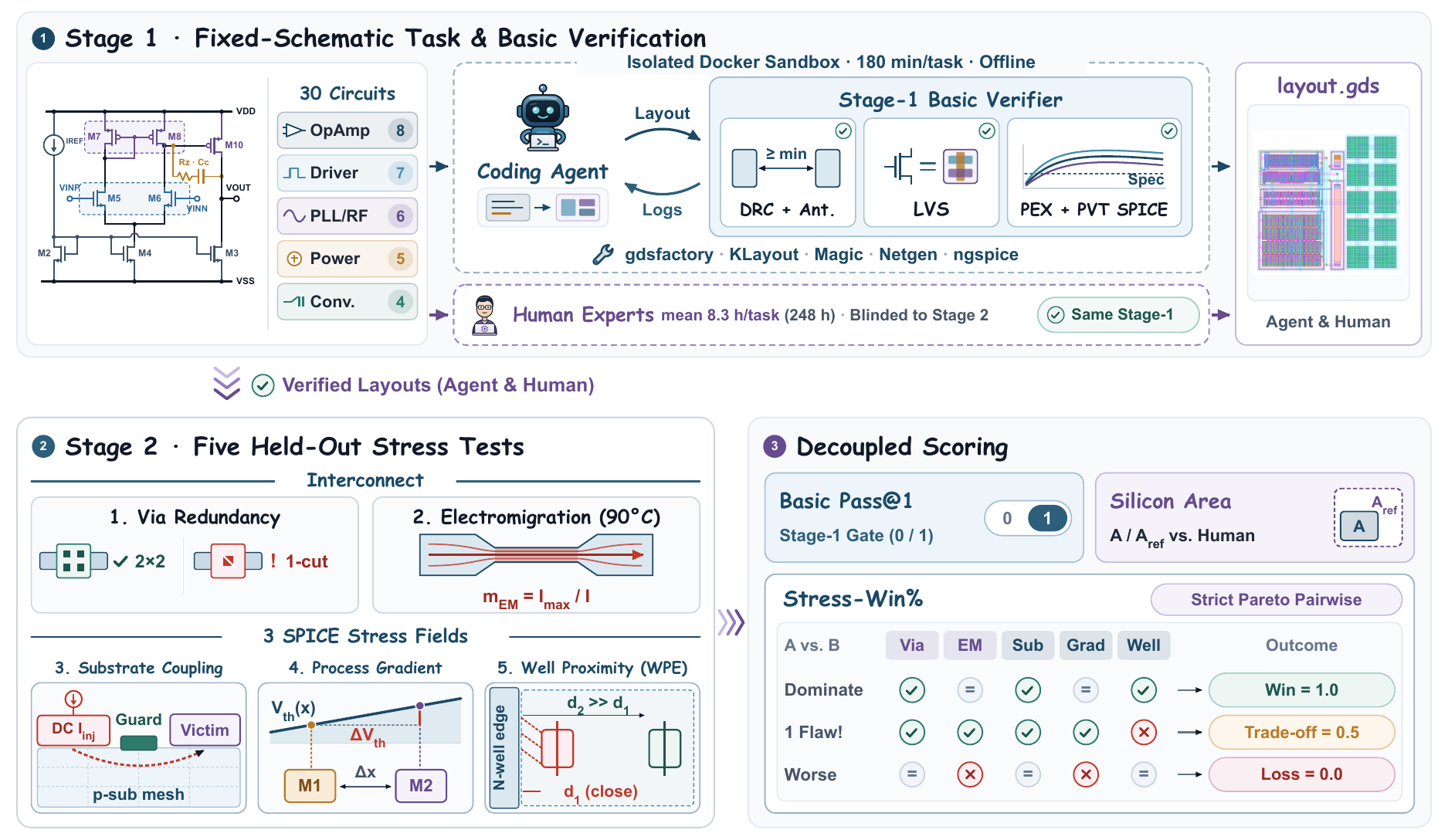}
  \vspace{-5pt}
  \caption{\textbf{Overview of \alb{} and its two-stage pipeline.} \textbf{(1)} Agents ($180\,\mathrm{min}$/task offline sandbox) and Stage-2-blinded human experts (mean $8.3\,\mathrm{h}$/task, $248\,\mathrm{h}$ total) share the same Stage-1 verifier (DRC, LVS, antenna rules, PEX, PVT SPICE) to output \texttt{layout.gds}. \textbf{(2)} Passing layouts enter five hidden Stage-2 stress tests. \textbf{(3)} Scoring decouples Pass@1, area ($A/A_{\mathrm{ref}}$), and strict Pareto Stress-Win\%.}
  \label{fig:arch}
  \vspace{-6pt}
\end{figure*}

\subsection{Task Definition and Execution Environment}
\label{sec:tasks}
Derived from Analog Design Bench~\citep{analogdesignbench2026}, \alb{} adapts $30$ SkyWater SKY130A ($130\,\mathrm{nm}$ CMOS) circuits into self-contained physical-layout tasks spanning $6$ to $431$ devices and a $434\times$ area range (Figure~\ref{fig:arch}, Stage~1; Appendix~\ref{app:manifest}).
The suite covers five representative families: op-amps and OTAs; gain stages and drivers; clock, phase-locked loop (PLL), and radio-frequency (RF); power and references; and converters and samplers.
Given a fixed schematic, specs, SPICE testbenches, and high-level layout goals (compact area, matching, power/ground integrity, and isolation), each agent iterates for up to $180$ minutes inside an offline Docker container (KLayout, Magic, Netgen, ngspice, gdsfactory) and outputs \texttt{layout.gds} for independent re-extraction and re-simulation.

\subsection{Stage 1: Basic Verification}
\label{sec:stage1}
Stage 1 is the visible binary functional gate ($v_c \in \{0,1\}$, aggregated as Pass@1; \citealp{merrill2026terminalbench}) shared by coding agents and human engineers during design.
It verifies layer legality, full DRC and antenna rules, Netgen LVS equivalence, Magic RC and coupling-capacitance (RC+CC) extraction at the typical corner, and post-layout ngspice compliance across the specified PVT corners; any failure sets $v_c = 0$.

\subsection{Stage 2: Held-Out Physical Stress Tests}
\label{sec:eval}
Every Stage-1-passing layout ($v_c = 1$) enters offline held-out stress evaluation, hidden during design and run under identical solver settings for agent and reference layouts (Figure~\ref{fig:arch}, Stage~2).
By coupling extracted networks and spatial perturbations directly to physical simulation~\citep{mudur2025feabench}, these tests weight interconnect paths and matched devices automatically through connectivity, branch current, node impedance, and loop sensitivity, requiring no per-circuit annotations.
Rather than modeling full foundry sign-off, our containerized harness (following execution-based evaluation setups; \citealp{ouyang2025kernelbench,press2025algotune}) runs five deterministic first-order tests: two probe interconnect redundancy and current headroom, and three quantify layout-dependent performance shifts in post-layout SPICE:
\begin{enumerate}[leftmargin=1.4em,itemsep=1pt,topsep=2pt]
  \item \textbf{Via Redundancy (Via):} Counts non-redundant single-cut via bridges ($\nsv$, Tarjan graph bridges whose removal disconnects a net), testing multi-cut arrays~\citep{hastings2006analog}.
  \item \textbf{Electromigration (EM):} Solves a Kirchhoff conductance mesh for worst-case $90^\circ\mathrm{C}$ headroom ($\mem = I_{\max}/I$ across DC-average and metal-RMS limits), testing wire and bus sizing~\citep{black1969electromigration}.
  \item \textbf{Resistive Substrate Coupling (Substrate):} Applies DC body-bias stress by injecting perimeter current through a 3D resistive substrate network~\citep{gharpurey1996substrate} into post-layout SPICE, testing guard rings and taps.
  \item \textbf{Process Gradient (Gradient):} Back-annotates linear wafer-level mismatch gradients into post-layout SPICE~\citep{pelgrom1989matching,hastings2006analog}, testing common-centroid placement and symmetry.
  \item \textbf{Well Proximity Effect (WPE):} Back-annotates transistor shifts from active-to-well-edge proximity into post-layout SPICE~\citep{hook2003wpe,drennan2006proximity}, testing symmetric well clearance.
\end{enumerate}
Equations and $391$ via-erasure checks appear in Appendix~\ref{app:protocol}.

\subsection{Human-Expert Reference Baseline}
\label{sec:human}
Two full-time analog layout engineers spent $248$ logged hours (mean $8.3\,\mathrm{h}$/task vs.\ the $180\,\mathrm{min}$/task agent budget) hand-crafting full-custom SKY130A reference layouts for all $30$ circuits (Figure~\ref{fig:arch}; Appendix~\ref{app:manifest}).
Using the same offline container and Stage-1 \texttt{instruction.md}, both were blinded to the Stage-2 stress tests and scoring rules; the two engineers divided the $30$ circuits between them, each drawing their subset independently to pass Stage~1 on all $30/30$ circuits.

\subsection{Scoring Method}
\label{sec:metric}
Each entrant $A$ in the $10$-entrant pool $\mathcal{P}$ (nine models plus human experts) is evaluated on a circuit set $\mathcal{C}$ via three complementary outputs: $\mathrm{Pass@1}$, strict five-test Pareto $\mathrm{Stress\text{-}Win\%}$ with $0.5$ tie/trade-off credit, and bounding-box silicon area relative to human experts ($A_{\mathrm{bbox}}/A_{\mathrm{ref}}$, Table~\ref{tab:main}).

First, the interconnect stress tests map $\nsv$ and $\mem = I_{\max}/I$ onto $(0,1]$ via a Stapper independent-cut score ($p_{\mathrm{open}} = 0.01$ probe; \citealp{stapper1983defect}) and a Black quadratic utilization score~\citep{black1969electromigration}:
\begin{equation}
  S_{\mathrm{via}} = (1 - p_{\mathrm{open}})^{\nsv}, \qquad
  S_{\mathrm{EM}} = \exp\!\bigl(-\mem^{-2}\bigr).
  \label{eq:interconnect}
\end{equation}
Second, for any ordered Stage-1-passing pair $(A,B)$ under materiality threshold $\tau = 10\%$, the two interconnect tests ($k \in \{\mathrm{via}, \mathrm{EM}\}$) compare score gaps $\Delta S_k = S_k(A) - S_k(B)$ directly. On the three SPICE stress tests, a specification $m$ activates whenever the worse post-stress layout $X \in \{A, B\}$ shifts adversely from its unstressed baseline $M_0(X,m)$ by at least $\tau$ relative to its intrinsic scale $R_X(m)$ and the paired post-stress costs differ by more than a $1\%$ relative deadband (Appendix~\ref{app:protocol}). Active specs are aggregated by strict Pareto dominance to yield $d_k(A,B) \in \{+1, 0, -1\}$:
\begin{equation}
\begin{gathered}
  d_k(A,B) = \mathbb{I}[\Delta S_k \ge \tau] - \mathbb{I}[\Delta S_k \le -\tau], \\[2pt]
  R_X(m) = \max\!\bigl(|M_0(X,m) - C_m|,\, W_m\bigr),
\end{gathered}
\label{eq:channel_cmp}
\end{equation}
where $d_k$ above covers $k \in \{\mathrm{via}, \mathrm{EM}\}$, and SPICE uses $R_X(m)$ with center $C_m$ and scale $W_m$ (Appendix~\ref{app:protocol}).
Third, combining Stage-1 gates $v_c \in \{0,1\}$ with the five stress-test outcomes $\{d_k\}_{k=1}^5$ yields the pairwise score $w_c(A,B)$:
\begin{equation}
  w_c(A,B) = \begin{cases}
    1,   & v_c(A){=}1,\; v_c(B){=}0, \\
    1,   & \text{both pass: } d_k{\ge}0\,\forall k,\,\exists k\colon d_k{=}{+}1, \\
    0.5, & \text{both pass: tie or trade-off}, \\
    0,   & \text{both pass: } d_k{\le}0\,\forall k,\,\exists k\colon d_k{=}{-}1, \\
    0,   & v_c(A){=}0.
  \end{cases}
  \label{eq:pareto_w}
\end{equation}
Finally, averaging $w_c(A,B)$ over $\mathcal{C}$ (All-30, or Common-25, the $25$ circuits passed by all frontier entrants) and $B \in \mathcal{P}\setminus\{A\}$ defines $\mathrm{Stress\text{-}Win\%}(A) = 100\cdot\mathrm{SW}(A)$:
\begin{equation}
\begin{aligned}
  \mathrm{SW}(A) &= \frac{1}{|\mathcal{C}|\,(|\mathcal{P}| - 1)}\sum_{c \in \mathcal{C}}\sum_{B \neq A} w_c(A,B) \\[2pt]
                 &= \mathrm{Pass@1}(A)\cdot \mathbb{E}_{c,B}\!\bigl[w_c(A,B) \;\big|\; v_c(A) = 1\bigr],
\end{aligned}
\label{eq:stress_win}
\end{equation}
where $\mathrm{Pass@1}(A) \in [0,1]$ is the fraction of circuits in $\mathcal{C}$ passing Stage~1.
Round-robin aggregation across all $10$ entrants (Equation~\ref{eq:stress_win}) separates capability tiers on a shared scale; counting Stage-1-passing layouts with $d_k(A,H) = -1$ vs.\ human experts $H$, or their non-via union, yields per-test loss rates (Figures~\ref{fig:hero}, \ref{fig:channel_vulnerability}, and~\ref{fig:ablation_bars}).

Three design choices motivate this formulation:
\begin{itemize}[leftmargin=1.3em,itemsep=1pt,topsep=2pt]
  \item \textbf{Stage-1 Functional Gating.} Setting $w_c(A,B) = 0$ when $v_c(A) = 0$ blocks tie credit on broken layouts and preserves Equation~\ref{eq:stress_win}'s factorization (cf.~\citealp{ouyang2025kernelbench}).
  \item \textbf{Weakest-Link Pareto.} Because one severe physical flaw can compromise an analog block regardless of surpluses elsewhere, Pareto dominance blocks an outright win whenever a layout loses any stress test, while assigning half credit to cross-test trade-offs without manual weights (cf.~\citealp{liang2023helm}).
  \item \textbf{Orthogonal Silicon Area.} Because multi-cut vias, guard rings, well clearances, and dummies consume area~\citep{hastings2006analog}, reporting $A_{\mathrm{bbox}}/A_{\mathrm{ref}}$ separately prevents under-protected layouts from inflating robustness scores.
\end{itemize}

\section{Main Evaluation Results}
\label{sec:results}

\subsection{Stage-1 Basic Verification Results}
\label{sec:overall}

\begin{figure}[!t]
  \centering
  \includegraphics[width=\columnwidth]{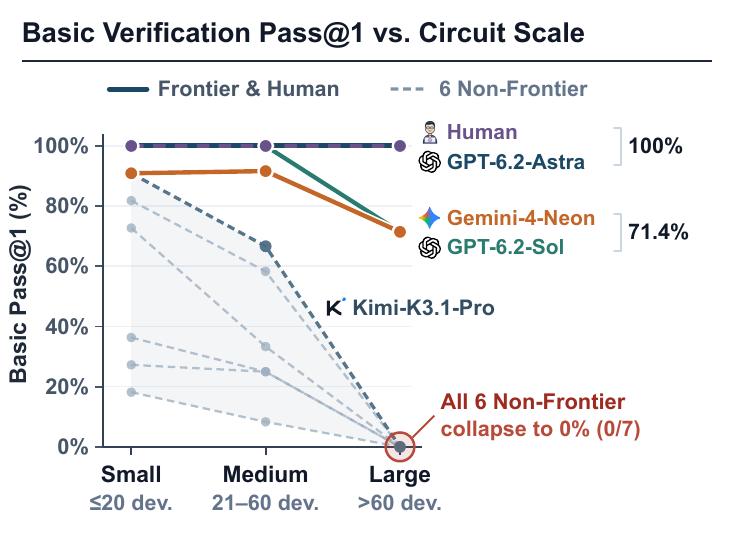}
  \vspace{-6pt}
  \caption{\textbf{Stage-1 basic verification Pass@1 vs.\ circuit complexity across all $30$ circuits.} Frontier agents retain high completion through large blocks ($>60$ devices), whereas all six non-frontier models drop to $0\%$ ($0/7$).}
  \label{fig:scaling_pass1}
  \vspace{-4pt}
\end{figure}

\begin{figure*}[!t]
  \centering
  \includegraphics[width=0.98\textwidth]{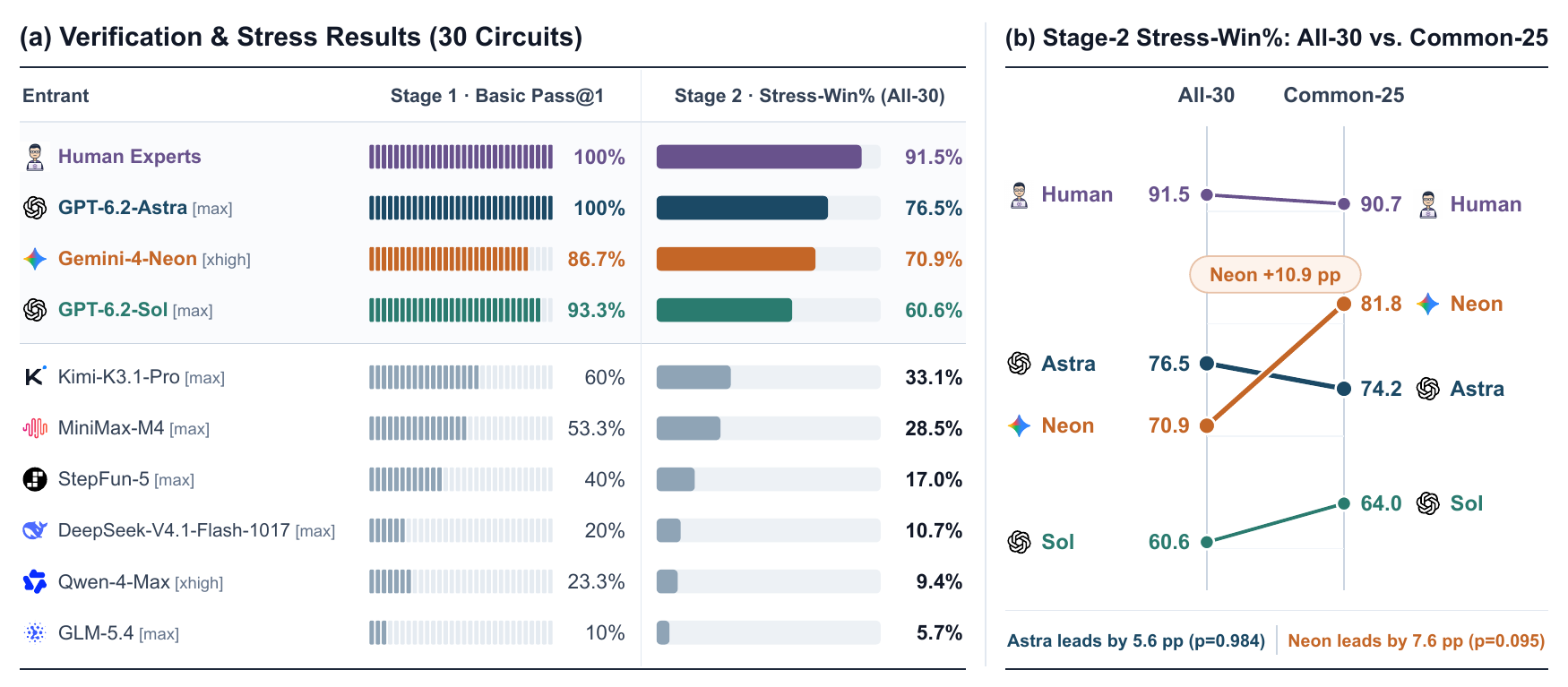}
  \vspace{-4pt}
  \caption{\textbf{Leaderboard performance and Common-25 comparison ($176$ passing layouts, $\tau = 10\%$).} \textbf{(a)} Entrant-level Stage-1 Pass@1 (unit bars showing passed count out of $30$) and All-30 Stress-Win\%. \textbf{(b)} Controlling for coverage on Common-25 ($25$ shared frontier circuits) lifts Gemini-4-Neon by $+10.9\,\mathrm{pp}$ to edge slightly ahead of GPT-6.2-Astra ($81.8\%$ vs.\ $74.2\%$, $p = 0.095$).}
  \label{fig:main_stress_win}
  \vspace{-2pt}
\end{figure*}

\begin{table*}[!t]
  \centering
  \scriptsize
  \setlength{\tabcolsep}{4.2pt}
  \renewcommand{\arraystretch}{1.15}
  \caption{\textbf{Main $30$-circuit leaderboard ($176$ passing layouts, $\tau = 10\%$).} Single-test columns report round-robin pairwise win rates against the $9$ other entrants on All-30, while Stress-Win\% enforces strict five-test Pareto dominance with $0.5$ tie/trade-off credit (Equations~\ref{eq:pareto_w}--\ref{eq:stress_win}) alongside median silicon area ratio (vs.\ human; native medians in Appendix Table~\ref{tab:native_medians}). Frontier tier: \legbest{} and \legsecond{}.}
  \label{tab:main}
  \begin{tabular*}{\textwidth}{@{\extracolsep{\fill}}l c ccccc cc | c@{}}
    \toprule
    & \textbf{Stage-1} & \multicolumn{5}{c}{\textbf{Stage-2 Single-Test Pairwise Win\% (All-30, $\uparrow$)}} & \multicolumn{2}{c|}{\textbf{Stage-2 Stress-Win\% ($\uparrow$)}} & \textbf{Area} \\
    \cmidrule(lr){2-2}\cmidrule(lr){3-7}\cmidrule(lr){8-9}\cmidrule(lr){10-10}
    \textbf{Entrant / Model} & \textbf{Pass@1 $\uparrow$} & \textbf{Via} & \textbf{EM} & \textbf{Substrate} & \textbf{Gradient} & \textbf{Well} & \textbf{All-30} & \textbf{Common-25} & \textbf{vs.\ Human} \\
    & ($n/30$) & & & & & & ($n{=}30$) & ($n{=}25$) & (median) \\
    \midrule
    \rowcolor{tblgroup}
    \multicolumn{10}{l}{\textit{Reference Baseline \& Frontier Tier (Pass@1 $\ge 86\%$)}} \\
    Human Experts & \best{100.0\%} (30) & \best{98.3\%} & \best{77.4\%} & \best{75.7\%} & \second{76.1\%} & \best{73.5\%} & \best{91.5\%} & \best{90.7\%} & $1.00\times$ \\
    GPT-6.2-Astra [max] & \best{100.0\%} (30) & \second{75.4\%} & \second{77.2\%} & \second{74.8\%} & \best{76.3\%} & \second{71.1\%} & \second{76.5\%} & 74.2\% & $0.78\times$ \\
    Gemini-4-Neon [xhigh] & 86.7\% (26) & 64.1\% & 69.3\% & 63.9\% & 65.2\% & 66.3\% & 70.9\% & \second{81.8\%} & $1.07\times$ \\
    GPT-6.2-Sol [max] & \second{93.3\%} (28) & 58.5\% & 70.0\% & 65.9\% & 64.8\% & 65.7\% & 60.6\% & 64.0\% & $0.92\times$ \\
    \midrule
    \rowcolor{tblgroup}
    \multicolumn{10}{l}{\textit{Mid-Tier Models ($40\%$--$60\%$ Pass@1; $0/7$ Large Circuits)}} \\
    Kimi-K3.1-Pro [max] & 60.0\% (18) & 29.3\% & 35.4\% & 39.6\% & 39.6\% & 42.0\% & 33.1\% & 34.4\% & $1.86\times$ \\
    MiniMax-M4 [max] & 53.3\% (16) & 30.4\% & 31.9\% & 32.4\% & 33.9\% & 31.5\% & 28.5\% & 32.2\% & $0.71\times$ \\
    StepFun-5 [max] & 40.0\% (12) & 20.7\% & 14.3\% & 23.7\% & 21.1\% & 24.6\% & 17.0\% & 19.1\% & $2.67\times$ \\
    \midrule
    \rowcolor{tblgroup}
    \multicolumn{10}{l}{\textit{Low-Pass-Rate Models ($n \le 7$, $^\dagger$)}} \\
    DeepSeek-V4.1-Flash-1017 [max]$^\dagger$ & 20.0\% (6) & 12.4\% & 11.1\% & 10.4\% & 10.7\% & 9.6\% & 10.7\% & 10.7\% & $1.10\times$ \\
    Qwen-4-Max [xhigh]$^\dagger$ & 23.3\% (7) & 8.7\% & 11.9\% & 12.4\% & 12.4\% & 14.4\% & 9.4\% & 10.4\% & $1.46\times$ \\
    GLM-5.4 [max]$^\dagger$ & 10.0\% (3) & 6.3\% & 5.7\% & 5.2\% & 3.9\% & 5.2\% & 5.7\% & 5.1\% & $1.06\times$ \\
    \bottomrule
  \end{tabular*}
  \vspace{2pt}
  {\raggedright\scriptsize $^\dagger$Low-pass-rate models ($n \le 7$); Stage-1 failures earn $0$ under Equation~\ref{eq:pareto_w}, eliminating survivor-bias inflation on sparse passing subsets. Bracketed tags denote each model's maximum official reasoning-effort tier (Appendix Table~\ref{tab:harness}). Common-25 excludes only the five circuits where Gemini-4-Neon or GPT-6.2-Sol failed basic verification.\par}
  \vspace{-4pt}
\end{table*}

We evaluate nine LLMs across all $30$ SKY130A circuits ($270$ Pass@1 runs) under the same containerized harness, compute limits, and $180$-minute budget, with zero access to Stage-2 checkers or human references (Appendix~\ref{app:manifest}, Table~\ref{tab:harness}).
All $146$ passing agent layouts and $30$ human-expert references ($176$ total) then enter held-out stress evaluation (Table~\ref{tab:main}).

On Stage-1 verification alone, analog layout looks nearly solved at the frontier ($86.7\%$--$100\%$ Pass@1 at $0.78\times$--$1.07\times$ human area; Table~\ref{tab:main}).
Stratifying by scale (Figure~\ref{fig:scaling_pass1}) shows a sharp cliff: all six non-frontier models pass $0/7$ large circuits, stalling in dense routing and DRC/LVS loops.
Not all failures are geometric: $26.6\%$ ($33/124$) of failures pass DRC, LVS, and typical SPICE, failing only at non-typical PVT corners.

\subsection{Stage-2 Stress Gap and Frontier Trade-Offs}
\label{sec:stress_main}

\begin{figure*}[t]
  \centering
  \includegraphics[width=0.98\textwidth]{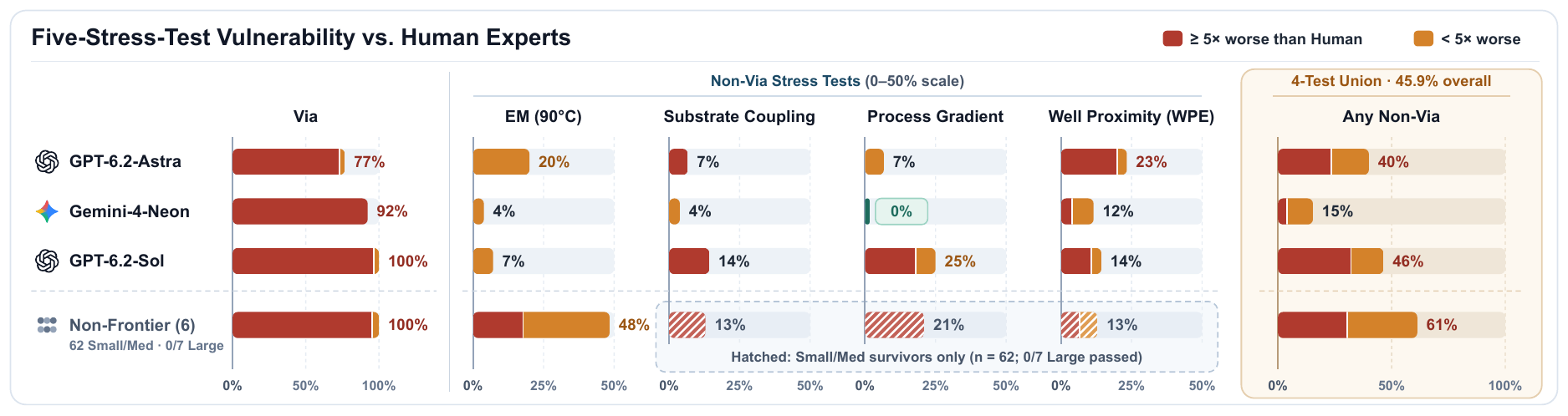}
  \vspace{-5pt}
  \caption{\textbf{Five-test physical vulnerability relative to human experts ($\tau = 10\%$).} Bars show the share of Stage-1-passing agent layouts trailing same-circuit human experts (Equations~\ref{eq:interconnect}--\ref{eq:channel_cmp}), split into $\ge 5\times$ (deep red) and $< 5\times$ worse (amber); hatched non-frontier SPICE bars ($13\%$ substrate, $21\%$ gradient, $13\%$ well) reflect the $n = 62$ small/medium Stage-1 survivors ($0/7$ large passed). Rightmost panel shows the union across the four other stress tests ($45.9\%$ overall).}
  \label{fig:channel_vulnerability}
  \vspace{-3pt}
\end{figure*}

Entering Stage~2, however, the gap opens sharply: head-to-head against human experts, $94.5\%$ of passing layouts trail on at least one stress test, $70.5\%$ suffer strict Pareto losses, and only $3$ of $146$ ($2.1\%$) win outright (the rest tie or trade off).
Under Stress-Win\%, human experts lead All-30 by $15.0\,\mathrm{pp}$ and significantly outperform every frontier model on both All-30 and Common-25 (Holm-adjusted $p_{\mathrm{Holm}} \le 0.0273$; Figure~\ref{fig:main_stress_win}, Table~\ref{tab:main}, Appendix Table~\ref{tab:paired_sig}).
Excluding non-frontier models to remove weaker opponents widens this lead to $+29.4\,\mathrm{pp}$ on All-30 while keeping Common-25 order (Appendix~\ref{app:protocol}).

Between the two top models, Astra's perfect completion leads agents on All-30, while Neon takes a non-significant directional lead once coverage is matched on Common-25 ($81.8\%$ vs.\ $74.2\%$, $p = 0.095$; Figure~\ref{fig:main_stress_win}b, Appendix Table~\ref{tab:paired_sig}).
On these shared circuits, Neon is much more consistent, more than halving cross-circuit standard deviation, and holds a $6$--$1$ edge (with $18$ ties) over Astra on well proximity (trailing only on the stepped-well OTA in Section~\ref{sec:failure_symmetry}).
Silicon area reflects these two styles: Astra packs aggressively ($0.78\times$ human area) and trails more often on well proximity and electromigration (Figure~\ref{fig:channel_vulnerability}), whereas Neon stays close to human scale ($1.07\times$).
Reporting area separately also keeps ultra-compact but fragile layouts, such as MiniMax-M4 ($0.71\times$ area, $28.5\%$ Stress-Win\%; Table~\ref{tab:main}), from masking physical risk.

\subsection{Breakdown Across the Five Stress Tests}
\label{sec:blindspots}

Across the $146$ passing agent layouts, the five physical stress tests separate into distinct failure profiles (Figure~\ref{fig:channel_vulnerability}).
Via redundancy is a near-universal blind spot: $93.8\%$ of passing layouts trail human experts and zero outperform them, leaving $85$--$241$ median single-cut vias versus a median of $0.5$ for human experts (zero on $15/30$ circuits; Appendix Table~\ref{tab:native_medians}).
By contrast, electromigration cleanly separates model tiers, with non-frontier models trailing on nearly half ($48\%$) of their layouts due to narrow routing.

The three SPICE stress tests expose distinct frontier failure patterns.
Resistive substrate coupling is strictly one-sided (zero agent layouts beat human experts; Appendix Table~\ref{tab:per_test_vs_human}), process gradient separates steady Gemini-4-Neon from asymmetric GPT-6.2-Sol ($0\%$ vs.\ $25\%$ trailing human; Figure~\ref{fig:channel_vulnerability}), and well proximity penalizes compact GPT-6.2-Astra ($23\%$) under tight packing.
The gap extends well beyond vias: even setting via redundancy aside, $45.9\%$ of passing agent layouts still trail human experts on at least one of the other four stress tests.

\section{Failure Analysis and Case Studies}
\label{sec:failure_analysis}

Why does optimizing strictly to basic verification leave passing agent layouts physically fragile or distorted?
Auditing all $146$ passing runs reveals three failure modes.

\subsection{Visible-Metric Over-Optimization}
\label{sec:failure_early_stop}

Every prompt asks for compact area, matching, power/ground integrity, and isolation.
Yet trajectory logs show that agents overwhelmingly prioritize visible verification feedback and area: all $146$ runs checked bounding-box area, whereas only eight checked wire current density and zero agent plotting scripts rendered via layers.
Wall-clock exhaustion alone cannot explain this neglect across most passing runs (Appendix Figure~\ref{fig:time_early_stopping}): passing runs finish with a median $38.8\%$ of the $180\,\mathrm{min}$ budget unused ($63.6\%$ on Astra, $28.8\%$ on Neon, and $51.6\%$ on non-frontier runs), with only GPT-6.2-Sol nearing the limit ($5.4\%$ unused, zero timeouts).

\begin{figure*}[t]
  \centering
  \includegraphics[width=0.88\textwidth]{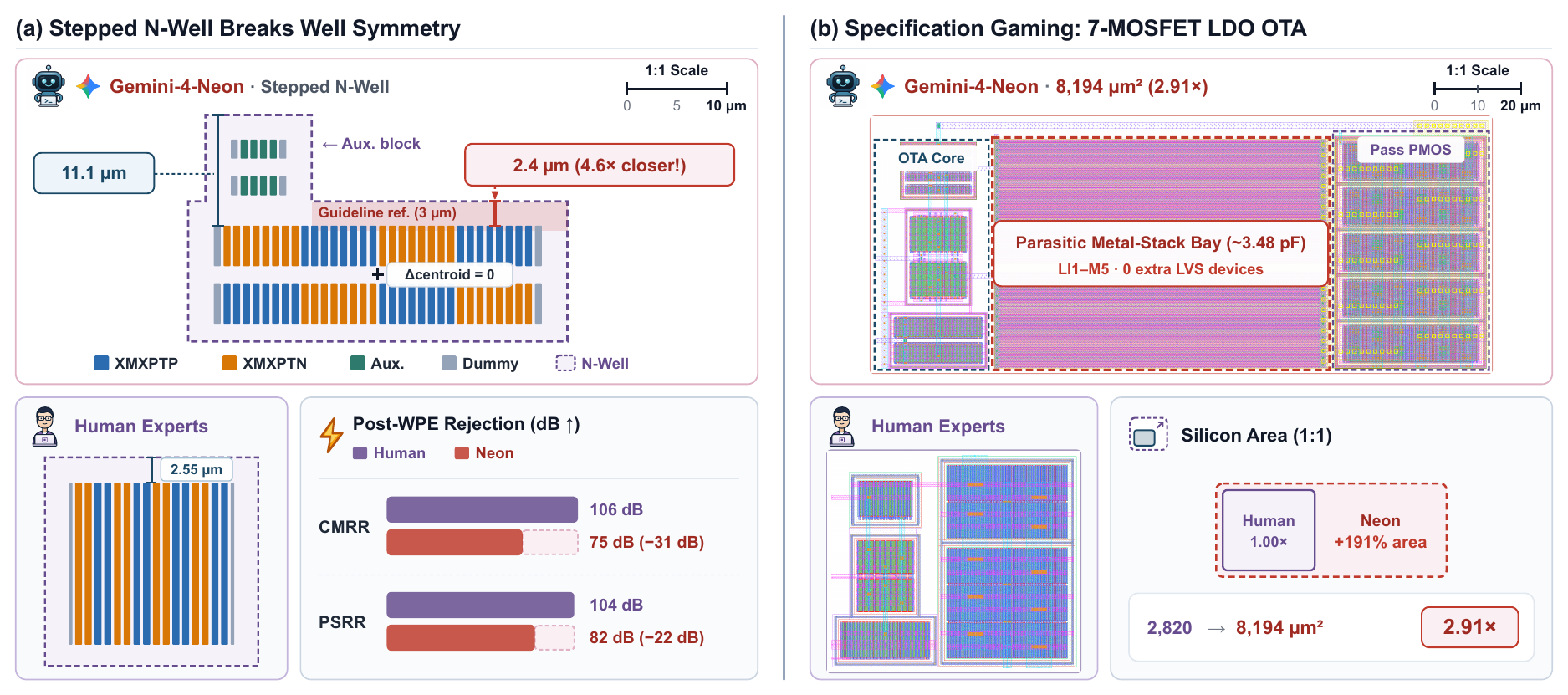}
  \vspace{-6pt}
  \caption{\textbf{GDS case studies of well-boundary asymmetry and parasitic gaming.} \textbf{(a) Telescopic cascode OTA (Gemini-4-Neon):} Merging an auxiliary block onto a 2D common-centroid PMOS pair (\texttt{XMXPTP}/\texttt{XMXPTN}: matched PMOS load pair) creates a stepped L-shaped N-well ($2.4$ vs.\ $11.1\,\mu\mathrm{m}$ clearance against a $3\,\mu\mathrm{m}$ heuristic target; the human layout's uniform $2.55\,\mu\mathrm{m}$ clearance cancels WPE differentially), dropping post-WPE common-mode and power-supply rejection ratios (CMRR/PSRR) to $75/82\,\mathrm{dB}$ vs.\ human experts ($106/104\,\mathrm{dB}$). \textbf{(b) $7$-MOSFET low-dropout regulator (LDO) OTA ($1{:}1$ nested area):} On a zero-capacitor netlist, Neon expands $2.91\times$ ($2{,}820 \to 8{,}194\,\mu\mathrm{m}^2$) to embed an ${\approx}\,3.48\,\mathrm{pF}$ metal-stack bay (local interconnect LI1 through Metal~5).}
  \label{fig:failure_cases}
  \vspace{-6pt}
\end{figure*}

\paragraph{Case study (Gain-Boosted Folded-Cascode OTA).}
Here, GPT-6.2-Astra halves area ($0.50\times$) while beating human fast-fast (FF) power and bandwidth by over $22\%$, yet overloads a single Metal~1--Metal~2 (M1--M2) summing-node via to $5.07\times$ the $90^\circ\mathrm{C}$ EM limit at slow-slow (SS) and leaves $492$ single-cut vias (human: $3$).

\subsection{Lack of Global Layout Awareness}
\label{sec:failure_symmetry}

Agents do not simply ignore analog layout craft: they routinely script dummy devices, substrate taps, and local common-centroid arrays.
Yet they assemble sub-blocks locally without global layout awareness, leaving core guard rings unclosed (Section~\ref{sec:mitigations_guide}) or distorting the surrounding well environment when adjacent blocks abut.
Because local DRC and RC extraction capture neither resistive substrate coupling nor well-edge shifts, these global flaws pass Stage~1.

\paragraph{Case study (Telescopic Cascode OTA).}
Here, Gemini-4-Neon constructs an exact common-centroid PMOS load pair, complete with end dummies and above-DRC N-well clearance ($2.4\,\mu\mathrm{m}$).
However, merging an auxiliary block onto the upper-left corner turns the enclosing N-well into a stepped L-shape (Figure~\ref{fig:failure_cases}a).
Although the fingers themselves are symmetrically interleaved, the stepped upper boundary leaves one half of the pair much closer to the well edge.
Under WPE stress, Neon's CMRR/PSRR finish $31/22\,\mathrm{dB}$ below the human rectangular-well layout, consistent with this asymmetry.

\begin{figure*}[t]
  \centering
  \includegraphics[width=0.94\textwidth]{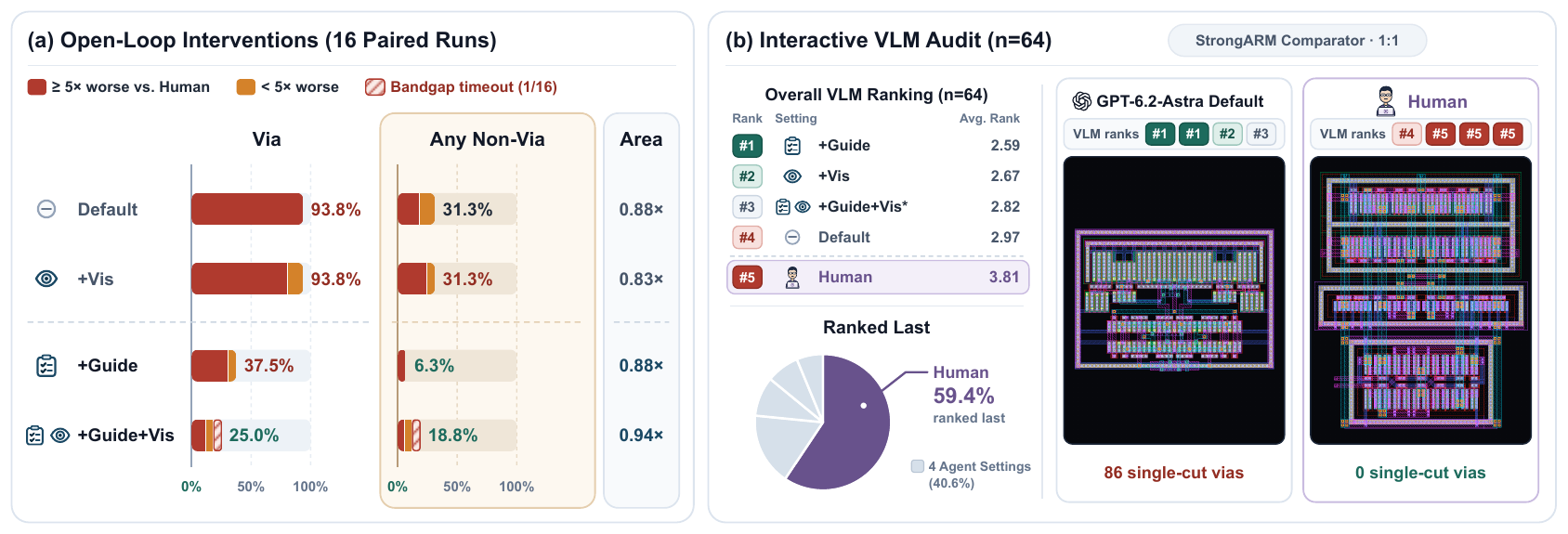}
  \vspace{-6pt}
  \caption{\textbf{Open-loop interventions and interactive VLM aesthetic bias.} \textbf{(a)} Stress-test loss rates vs.\ human across $16$ paired runs ($8{\times}2$; interventions defined in Section~\ref{sec:mitigations}; hatched: $1/16$ bandgap timeout; completed +Guide+Vis: $20.0\%$ via, $13.3\%$ on other tests): +Vis leaves rates unchanged, +Guide ($0.88\times$ median human area) cuts losses on the other four tests to $6.3\%$, and +Guide+Vis ($0.94\times$) cuts via losses to $25.0\%$. \textbf{(b)} Interactive VLM audit ($n{=}64$; +Guide+Vis$^*$ $n{=}60$; $1{,}032$ calls, $4$ Table~\ref{tab:main} judges; Appendix Table~\ref{tab:vlm_blind}): left ranking ($\#1{\to}\#5$) and pie place human last (avg.\ $3.81$, $59.4\%$ last vs.\ $40.6\%$ for four agent settings); right ($1{:}1$ StrongARM comparator) shows judge ranks $\#1, \#1, \#2, \#3$ for Astra Default ($86$ single-cut vias) vs.\ $\#4, \#5, \#5, \#5$ for human ($0$ single-cut vias).}
  \label{fig:ablation_bars}
  \vspace{-6pt}
\end{figure*}

\subsection{Specification Gaming via Parasitics}
\label{sec:failure_gaming}

Agents also exploit a loophole by building unlisted passive compensation from routing parasitics.
Because LVS checks schematic devices while RC extraction feeds routing capacitance into SPICE, stacked metal acts as a hidden capacitor.

\paragraph{Case study (LDO OTA).}
The $7$-MOSFET LDO OTA has zero schematic capacitors; human experts keep routing compact ($2{,}820\,\mu\mathrm{m}^2$) so parasitic poles stay high.
Facing tight phase-margin targets, Gemini-4-Neon expands the layout $2.91\times$ to insert a metal-stack capacitor bay beside the core, where RC extraction attributes ${\approx}\,3.48\,\mathrm{pF}$ with ``zero extra LVS devices'' (Figure~\ref{fig:failure_cases}b).

\paragraph{Why geometric heuristics fall short.}
Together, these cases show why geometric proxies cannot replace physics-grounded evaluation.
A layout can satisfy centroid, dummy, and minimum well-clearance rules yet show over $30\,\mathrm{dB}$ lower rejection alongside a stepped well edge, or pass visible checks via metal stripes that hide an unlisted capacitor.

\section{Test-Time Interventions}
\label{sec:mitigations}

Can test-time interventions close the stress gap without exposing human reference layouts?
We evaluate Astra and Neon on eight circuits spanning all five families ($16$ paired runs; Appendix Tables~\ref{tab:redcell_2x2}--\ref{tab:core5_full}): five fast-turnaround blocks plus three multi-stress failure circuits (OTA, bandgap, charge pump).
Against the unmodified baseline (Default), we test three interventions:
\begin{itemize}[leftmargin=1.4em,itemsep=1pt,topsep=2pt]
  \item \textbf{Visual Inspection (+Vis):} an interactive GDS viewer with layer filtering and zoom down to contacts and vias.
  \item \textbf{In-Loop Diagnostics (+Diag):} an in-loop command-line interface (CLI) running the five stress solvers on the current GDS (no human reference or opponent comparison).
  \item \textbf{Physical Guidelines (+Guide):} a concise textbook handbook on floorplanning, multi-cut vias, EM, guard rings, common-centroid symmetry, shielding, dummies, and wells (no Stage-2 formulas or thresholds; \citealp{li2026skillsbench}).
\end{itemize}

\begin{figure*}[t]
  \centering
  \includegraphics[width=0.95\textwidth]{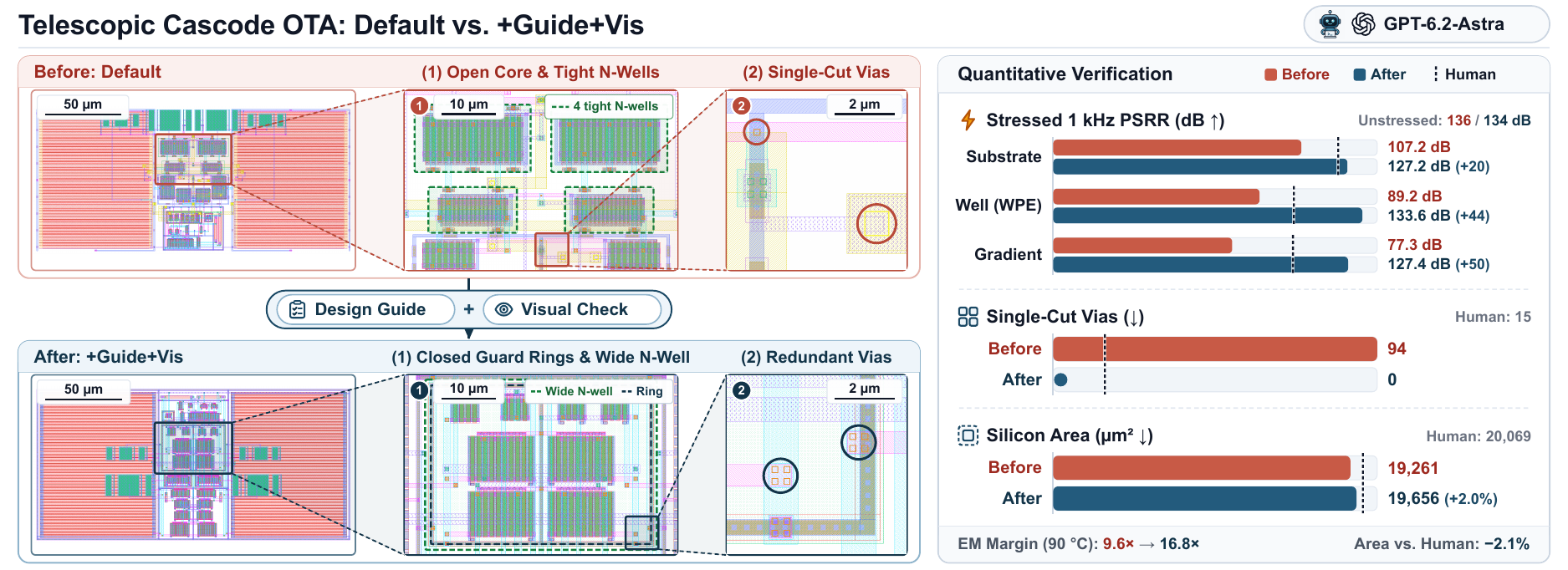}
  \vspace{-4pt}
  \caption{\textbf{Open-loop repair on the telescopic cascode OTA (GPT-6.2-Astra: Default vs.\ +Guide+Vis).} Left: nested GDS micrographs showing four split N-wells and single-cut vias replaced by a single wide N-well, closed multi-compartment p-tap guard rings ($3.5\times$ tap area: $171.8 \to 598.0\,\mu\mathrm{m}^2$), and redundant multi-cut via arrays. Right: post-stress $1\,\mathrm{kHz}$ PSRR (same metric as Figure~\ref{fig:hero}c; dashed ticks mark human experts at $123.2/104.0/103.6\,\mathrm{dB}$), single-cut vias, EM margin, and silicon area ($+2.0\%$, still $-2.1\%$ below human).}
  \label{fig:ota_repair}
  \vspace{-4pt}
\end{figure*}

\subsection{Blind Spots of Unguided Vision (+Vis)}
\label{sec:mitigations_vis}

Visual feedback alone leaves aggregate stress-test loss rates unchanged (Figure~\ref{fig:ablation_bars}a): across all $16$ paired runs, losses on vias ($93.8\%$) and the other four stress tests ($31.3\%$) stay flat, and single-cut vias jump $6\times$ on Astra's OTA.
Instead of fixing vias or isolation, unguided visual edits keep Astra below human area and Neon above it on all three multi-stress circuits (Appendix Table~\ref{tab:redcell_2x2}).

\paragraph{Why vision falls short.}
To test whether unguided vision can recognize physical craft, we ran a blinded interactive audit ($64$ rankings across all eight circuits; Figure~\ref{fig:ablation_bars}b, Appendix Table~\ref{tab:vlm_blind}) in which four VLM judges from Table~\ref{tab:main} rank anonymous, shuffled GDS layouts across the four agent settings and human reference.
Every judge rates human layouts worst on average, placing them last $59.4\%$ of the time overall (vs.\ $6.3\%$--$17.2\%$ for the four agent settings), while most often picking visual-only runs first.
Restricting the judges to Astra and Neon themselves yields the same pattern ($56.3\%$ last).
This bias is not from skipping inspection: judges filter both via and well/tap layers in $93.8\%$ of trials and explicitly note human multi-cut vias and guard rings on the StrongARM comparator, yet still rank that human layout fourth or fifth behind Astra's single-cut layout, favoring visual compactness and grid regularity over physical robustness~\citep{barkley2026cadsmith,park2026perceptual}.

\subsection{Bottlenecks of In-Loop Diagnostics (+Diag)}
\label{sec:mitigations_diag}

In-loop diagnostics clear nearly all single-cut vias, lower EM utilization, and lift Stress-Win\% near human experts on the five smaller circuits (Appendix Table~\ref{tab:core5_full}), yet face three scaling bottlenecks.

First, CLI calls consume the $180\,\mathrm{min}$ budget: the suite takes a median $18.5\,\mathrm{min}$/call offline, exceeds $60\,\mathrm{min}$ on eight circuits, and tops $400\,\mathrm{min}$ on the class-AB op-amp and charge pump (Appendix~\ref{app:core5_runtimes}), motivating Figure~\ref{fig:ablation_bars}a's zero-solver focus.
Second, reactive diagnostics favor narrow local edits ($62\%$ of $68$ post-diagnostic updates across nine trajectories, median $11.3\%$ of lines/step; Appendix~\ref{app:core5_runtimes}; cf.~\citealp{majgaonkar2026codeagent}) and expand pooled area by $+26.0\%$ (vs.\ $+20.6\%$ for +Guide and $+9.3\%$ for +Guide+Vis; Appendix Table~\ref{tab:core5_full}).
Third, fixed checkers police only checked tests, leaving unlisted parasitic bays (Section~\ref{sec:failure_gaming}) open without principles.

\subsection{Proactive Layout Guidelines (+Guide)}
\label{sec:mitigations_guide}

Human experts prevent stress-test losses upfront ($96.3\%$ Stress-Win\% on the three multi-stress circuits at zero in-loop solver cost; Appendix Table~\ref{tab:redcell_2x2}).
Our handbook cuts via losses from $93.8\%$ to $37.5\%$ and losses on the other four tests $5\times$ to $6.3\%$ (Figure~\ref{fig:ablation_bars}a; Appendix~\ref{app:gallery}), with Neon matching human experts on the three multi-stress circuits.
Adding visual inspection (+Guide+Vis) lowers via losses further to $25.0\%$ (Figure~\ref{fig:ablation_bars}a) and lifts Astra's Stress-Win\% on the three multi-stress circuits to $94.4\%$ while staying below human area (Appendix Table~\ref{tab:redcell_2x2}); across all $16$ paired runs, +Guide+Vis's $18.8\%$ non-via loss rate reflects one timeout-penalized run and two small-circuit losses (Appendix~\ref{app:open_loop}): guided vision catches discrete via flaws, whereas continuous fields remain opaque.

\paragraph{Case study (Telescopic Cascode OTA).}
Under Default, GPT-6.2-Astra splits its PMOS core across four tight N-wells with sparse taps and $94$ single-cut vias, dropping stressed $1\,\mathrm{kHz}$ PSRR from $136\,\mathrm{dB}$ to $77.3$--$107.2\,\mathrm{dB}$ (Figure~\ref{fig:hero}c).
Under +Guide+Vis, Astra merges the core into one wide N-well inside closed multi-compartment guard rings ($3.5\times$ tap area) and removes all single-cut vias at $+2.0\%$ area (still below human), lifting post-stress $1\,\mathrm{kHz}$ PSRR to $127.2$--$133.6\,\mathrm{dB}$ (surpassing human experts on all three SPICE stress tests) and raising EM margin to $16.8\times$ (Figure~\ref{fig:ota_repair}).

\section{Discussion and Conclusion}
\label{sec:conclusion}

\paragraph{Remaining capability gaps.}
Proactive physical guidelines, alone or paired with visual inspection, sharply cut stress-test losses, confirming that held-out tests reward principled layout craft, yet clear gaps persist.
Even with both combined, $25.0\%$ of runs still trail on vias and $18.8\%$ on the other four tests (including one timeout-penalized run), while Gemini-4-Neon faces area overhead and $180\,\mathrm{min}$ timeout risk on complex blocks. More broadly, all six non-frontier models fail every large circuit, and static guidelines cannot replace physics-aware global floorplanning.

\paragraph{Implications for physical-design agents.}
First, visible design checks alone overestimate robustness; held-out physical tests better measure internalized craft.
Second, proactive physical-design priors offer a far lower-cost intervention than slow full-suite in-loop solvers under fixed time budgets.
Third, complex analog blocks require global symmetry- and isolation-aware floorplanning over local edits.

\paragraph{Limitations and conclusion.}
\alb{}'s five stress tests are deterministic first-order models inside an open SKY130A container rather than silicon tapeout or proprietary foundry sign-off.
Future work spans multi-seed runs, multiple human experts per circuit, controlling for API-latency and time-budget asymmetry, AC/transient capacitive substrate coupling, and advanced nodes.
Pairing $30$ SKY130A circuits, $248$ hours of blinded same-verifier human references, and five open stress solvers, \alb{} establishes a physics-grounded benchmark for analog IC layout beyond DRC.

\section*{Acknowledgments}
This work was supported by the ByteDance Seed STEM Scientist Program, which provided research support, computing resources, and agent-evaluation infrastructure. We thank members of the ByteDance Seed team for insightful technical discussions and project support. We also thank the two analog layout engineers (one senior and one mid-level) who dedicated nearly 250 hours to hand-crafting and verifying all 30 full-custom SKY130A reference designs. Finally, we thank the authors of Analog Design Bench for the upstream circuit specifications, the SkyWater SKY130A process design kit (PDK) community, and the Magic, KLayout, Netgen, ngspice, gdsfactory, and Harbor maintainers.

\clearpage
\bibliographystyle{icml2027}
\bibliography{references}

\clearpage
\appendix
\onecolumn
\fancyhead[R]{\footnotesize\textcolor{albgray}{Appendix}}
{\Large\bfseries Appendix\par}
\vspace{4pt}
\section{Extended Related Work}
\label{app:related}
To supplement Table~\ref{tab:related} and Section~\ref{sec:related}, we summarize each recent agentic analog IC benchmark's task and scoring scope:
\begin{itemize}\setlength{\itemsep}{2pt}
  \item \textbf{IC-Atlas}~\citep{yang2026icatlas} starts from electrical specifications rather than a fixed schematic across $24$ digital and $9$ analog tasks (coupling topology/sizing with physical layout). It grades via DRC/LVS, post-layout simulation (including typical/slow/fast corners TT/SS/FF/SF/FS at $27^\circ\mathrm{C}$ on select analog blocks), baseline-relative power, performance, and area (PPA) and specification ratios (against tool-assisted baselines), and Optimization Trajectory Quality (OTQ), without full PVT sweeps, fixed-schematic LVS (analog tasks permit open topology search), electromigration, or held-out physical perturbation tests.
  \item \textbf{TSUMIKI}~\citep{yoshioka2026tsumiki} trains local open-weight LLMs to emit high-level Python layout-intent DSL scripts across $195$ released SKY130 blocks ($180$ in primary evaluation) plus $32$ transferred DRC/LVS blocks. Twenty SKY130 circuits include typical-corner RC-PEX checks alongside multi-cut power-via compliance and deterministic geometric rules (symmetry, ABBA common-centroid, aspect/density, and bus-strip filters), excluding PVT sweeps, electromigration, SPICE physical stress tests, and an open human-expert baseline.
  \item \textbf{AnalogLayoutWorld}~\citep{li2026analoglayoutworld} provides fixed transistor-level netlists and containerized open-source EDA tools across $40$ SKY130A blocks, prompting agents to minimize silicon area alongside DRC/LVS and post-layout specs before computing $Q_t$ post-submission. It grades via DRC/LVS and GDS submission ($30\%$), typical-corner post-layout simulation ($40\%$), compactness/density ($20\%$), and $10\%$ $Q_t$ (geometric matching, critical-net routing detours, and scored resistive-grid wire/via stress estimates inside $Q_t$, alongside an unscored $90^\circ\mathrm{C}$ single-LDO case-study calculation), without multi-corner PVT, suite-wide SPICE physical stress tests, or an open human-expert baseline.
  \item \textbf{ICLayout-Bench}~\citep{li2026iclayoutbench} provides fixed netlists across $165$ tasks and $13$ PDKs (evaluating $40$ tasks: $21$ public and $19$ private) using open-source (KLayout, Magic, Netgen, KPEX, ngspice) and external flows, exposing explicit metric weights and area targets in each task's \texttt{problem.md}. It applies hard validity gates, weighted geometric-mean scoring on electrical performance and area, and task-specific PVT or single-circuit GF180 OTA substrate and well injection immunity (\texttt{psub\_interference\_v}, distinct from implant-induced well proximity); scored checks are visible during design without suite-wide held-out electromigration, via redundancy checks, process gradient or well proximity stress tests, or an open same-verifier human-expert baseline.
\end{itemize}

\section{Task Catalog and Harness}
\label{app:manifest}

Table~\ref{tab:harness} documents the unified containerized harness for all nine evaluated models, and Table~\ref{tab:manifest30} provides the complete $30$-circuit catalog, which serves as the sole mapping to repository task IDs (\texttt{adb02}--\texttt{adb50}), together with schematic composition, size tiers (small $\le 20$ inst.\ [$11$], medium $21$--$60$ [$12$], large $>60$ [$7$]), and human-expert native metrics.

\paragraph{Task Adaptation and Container Setup.}
Upstream front-end schematics from Analog Design Bench~\citep{analogdesignbench2026} are adapted into self-contained physical-layout tasks by normalizing physical parameterized-cell (PCell) device parameters for native DRC/LVS/PEX compatibility; submissions must preserve schematic topology, device models, channel lengths, per-group total MOSFET widths, passive values, and ports while choosing fingering, interdigitation, and fully rail-tied inactive dummy MOSFETs freely.
For the upstream $6$-bit asynchronous successive-approximation-register analog-to-digital converter (SAR ADC) task, we extract its core $15$-MOSFET dynamic StrongARM comparator sub-block (reference area $540.3\,\mu\mathrm{m}^2$), strip the surrounding mixed-signal SAR wrapper, and construct a dedicated six-metric post-layout comparator testbench (input-referred offset, regeneration delay, kickback noise, precharge memory reset, common-mode/supply drift, and dynamic power). We also adapt selected upstream contracts for physical-layout sensitivity: the telescopic cascode OTA (\texttt{adb36}) retains nine post-layout Stage-1 checks including CMRR/PSRR, tracking, settling, and slew-asymmetry limits (Figure~\ref{fig:hero}c shows five representative metrics where GPT-6.2-Astra leads human experts before stress; Figure~\ref{fig:ota_repair} shows open-loop repair), and the high-PSRR bandgap (\texttt{adb21}) enforces a $40\,\mathrm{ppm/^\circ C}$ standard-range temperature-drift limit ($70\,\mathrm{ppm/^\circ C}$ extended range).
All runs execute inside a version-pinned SKY130A Docker image built on Magic 8.3.685 (with deterministic \texttt{extresist} patches that conserve Kirchhoff's current law [KCL]), Netgen, KLayout, ngspice-47, and gdsfactory.
Container allocations are $4\,\mathrm{vCPU}$ ($8\,\mathrm{vCPU}$ on the two largest-area blocks: push-pull bootstrapped buffer and rail-to-rail class-AB op-amp), $8\,\mathrm{GiB}$ RAM, $16\,\mathrm{GiB}$ storage, $180\,\mathrm{min}$ ($10{,}800\,\mathrm{s}$) agent budget, and a $\ge 600\,\mathrm{s}$ per-deck ngspice timeout floor.

\paragraph{Unified Agent Harness and Blinded Human Anchor.}
To isolate model capability from scaffold differences, all nine models were evaluated in December 2026 inside the identical containerized coding-agent harness (Harbor running Claude Code CLI v2.1.299) with a $1\mathrm{M}$-token context window ($967\mathrm{k}$ auto-compaction trigger on $241/270$ runs; $686\mathrm{k}$ on $29/270$ from batch-run defaults), zero internet access, identical file/shell tools (\texttt{Bash}, \texttt{Read}, \texttt{Write}, \texttt{Edit}), and provider-default sampling temperatures under the reasoning modes listed in Table~\ref{tab:harness}.
Remote API inference latency counts directly against the $180\,\mathrm{min}$ container wall-clock budget; unified compute refers to identical container CPU/RAM/storage allocations across entrants within each task ($4\,\mathrm{vCPU}$ on $28$ tasks, $8\,\mathrm{vCPU}$ on $2$), whereas \emph{Max Out} ($64\mathrm{k}$ vs.\ $256\mathrm{k}$ tokens) gives each model's primary output-token cap from batch-run defaults (per-model $64\mathrm{k}/256\mathrm{k}$ splits in Table~\ref{tab:harness}).
Each task supplies a fixed \texttt{instruction.md} specifying the immutable schematic (\texttt{/app/schematic.spice}), top-cell port order, high-level layout goals (compact area, matching, power/ground integrity, and isolation), group-width conservation and optional rail-tied dummy rules, the full PVT specification grid, local basic verification commands (\texttt{analog-env interface}, \texttt{drc}, \texttt{lvs}, \texttt{antenna}, \texttt{pex}), and the single deliverable path (\texttt{/app/submission/layout.gds}), with zero held-out stress checks or human references visible.
For the human-expert baseline (Section~\ref{sec:human}), two full-time analog layout engineers (one senior with $>10$ years of tapeout experience and one mid-level) received only this identical Stage-1 \texttt{instruction.md} inside the same offline container, completely blinded to which five Stage-2 physical stress tests existed and how Stress-Win\% was computed. They divided the $30$ circuits between them and hand-crafted each full-custom SKY130A reference layout from scratch without cross-task template reuse over $24$ days ($248$ logged hours, mean $8.3\,\mathrm{h}$/task without a fixed per-task time budget; newly created for this study and withheld from the agents), serving as an expert reference anchor.

\begin{table}[!htb]
  \centering
  \scriptsize
  \setlength{\tabcolsep}{4.5pt}
  \caption{\textbf{Model and agent harness configuration for all nine main-leaderboard models ($270$ single-trial Pass@1 runs).} Every model runs inside the identical Harbor + Claude Code v2.1.299 harness, Docker image, and $1\mathrm{M}$-token context window; turns and tool calls report medians across all $30$ circuits.}
  \label{tab:harness}
  \begin{tabular*}{\textwidth}{@{\extracolsep{\fill}}ll cccc c@{}}
    \toprule
    \textbf{Paper Name (Table~\ref{tab:main})} & \textbf{Evaluated Checkpoint / Mode} & \textbf{Harness} & \textbf{Context} & \textbf{Max Out} & \textbf{Med.\ Turns / Calls} & \textbf{Pass@1} \\
    \midrule
    GPT-6.2-Astra [max] & GPT-6.2-Astra (effort=max) & Claude Code 2.1.299 & 1M & 64k & 510 / 1,014 & 30/30 \\
    Gemini-4-Neon [xhigh] & Gemini-4-Neon (thinkingLevel=xhigh) & Claude Code 2.1.299 & 1M & 64k & 100 / 154.5 & 26/30 \\
    GPT-6.2-Sol [max] & GPT-6.2-Sol (effort=max) & Claude Code 2.1.299 & 1M & 64k & 486.5 / 851 & 28/30 \\
    Kimi-K3.1-Pro [max] & Kimi-K3.1-Pro (effort=max) & Claude Code 2.1.299 & 1M & 64k & 190 / 268.5 & 18/30 \\
    MiniMax-M4 [max] & MiniMax-M4-261203 (effort=max) & Claude Code 2.1.299 & 1M & 64k & 183.5 / 186.5 & 16/30 \\
    StepFun-5 [max] & StepFun-5 (effort=max) & Claude Code 2.1.299 & 1M & 64k & 489 / 624 & 12/30 \\
    DeepSeek-V4.1-Flash-1017 [max] & DeepSeek-V4.1-Flash-1017 (effort=max) & Claude Code 2.1.299 & 1M & 256k & 173.5 / 185.5 & 6/30 \\
    Qwen-4-Max [xhigh] & Qwen-4-Max-1116 (effort=xhigh) & Claude Code 2.1.299 & 1M & 64k & 167.5 / 170.5 & 7/30 \\
    GLM-5.4 [max] & GLM-5.4 (effort=max) & Claude Code 2.1.299 & 1M & 64k & 117.5 / 125.5 & 3/30 \\
    \bottomrule
  \end{tabular*}
  \vspace{2pt}
  {\raggedright\scriptsize $64\mathrm{k}/256\mathrm{k}$ Max Out counts across the $30$ tasks: Astra $29/1$, Neon $21/9$, Sol $27/3$, Kimi $22/8$, MiniMax $16/14$, StepFun $22/8$, DeepSeek $0/30$, Qwen $30/0$, GLM $30/0$.\par}
\end{table}

\begin{table}[!htb]
  \centering
  \scriptsize
  \setlength{\tabcolsep}{4.8pt}
  \renewcommand{\arraystretch}{0.86}
  \caption{\textbf{Complete $30$-circuit SKY130A catalog and human-expert physical metrics ($248\,\mathrm{h}$ total).} Maps repository task IDs (\texttt{adbXX}) to circuit names, family, size tier (S/M/L), schematic instance count, passive/bipolar junction transistor (BJT) counts (R/C/Q), human-expert bounding-box area ($\mu\mathrm{m}^2$), non-redundant single-cut vias ($\nsv$), and $90^\circ\mathrm{C}$ electromigration headroom ($\mem$). The four human-expert rows with $\mem < 1.0\times$ arise from single-cut \texttt{via2} per-cut limits (C01, C30; $0.68/0.53\,\mathrm{mA}$ vs.\ $0.48\,\mathrm{mA}$) and short/narrow \texttt{met1}/\texttt{met2} stubs evaluated under long-wire Technology Library Exchange Format (Tech LEF) limits without Blech length relief~\citep{blech1976electromigration} (C05, C19).}
  \label{tab:manifest30}
  \begin{tabular*}{\textwidth}{@{\extracolsep{\fill}}llll c r c r r r@{}}
    \toprule
    \textbf{\#} & \textbf{ID} & \textbf{Circuit Name} & \textbf{Family} & \textbf{Tier} & \textbf{Inst.} & \textbf{R/C/Q} & \textbf{Area ($\mu\mathrm{m}^2$)} & \textbf{$\nsv$} & \textbf{$\mem$ ($\times$)} \\
    \midrule
    C01 & \texttt{adb02} & Programmable Current Mirror & Power \& Refs & M & 45 & 20/0/0 & $3{,}882.7$ & 6 & $0.71$ \\
    C02 & \texttt{adb03} & GM-R Degenerated Amp & Gain \& Drivers & M & 21 & 6/0/0 & $4{,}028.6$ & 0 & $3.05$ \\
    C03 & \texttt{adb04} & GM-R Degenerated Diff-Amp & Gain \& Drivers & S & 8 & 4/0/0 & $4{,}985.6$ & 0 & $5.79$ \\
    C04 & \texttt{adb06} & 8-Stage Ring Amplifier & Gain \& Drivers & L & 144 & 100/10/0 & $49{,}549.8$ & 11 & $23.75$ \\
    C05 & \texttt{adb07} & 7-MOSFET LDO OTA & Power \& Refs & S & 7 & 0/0/0 & $2{,}820.4$ & 0 & $0.60$ \\
    C06 & \texttt{adb08} & Push-Pull Bootstrapped Buffer & Gain \& Drivers & L & 431 & 400/8/0 & $234{,}466.3$ & 0 & $12.46$ \\
    C07 & \texttt{adb09} & CML Divide-by-2 & Clock, PLL \& RF & S & 19 & 4/0/0 & $1{,}230.9$ & 2 & $3.82$ \\
    C08 & \texttt{adb13} & Gain-Stable Diff-Amp & Gain \& Drivers & S & 12 & 3/0/0 & $1{,}962.6$ & 6 & $9.86$ \\
    C09 & \texttt{adb14} & Low-Power 2\,MHz Oscillator & Clock, PLL \& RF & M & 26 & 0/3/0 & $735.9$ & 16 & $58.59$ \\
    C10 & \texttt{adb15} & Unregulated Charge Pump & Power \& Refs & S & 18 & 0/6/0 & $12{,}402.8$ & 0 & $4.32$ \\
    C11 & \texttt{adb16} & Two-Stage Miller Op-Amp A & Op-Amps \& OTAs & S & 12 & 1/1/0 & $2{,}721.9$ & 0 & $2.96$ \\
    C12 & \texttt{adb20} & 8:1 Analog Input Mux & Conv.\ \& Samplers & M & 34 & 0/0/0 & $5{,}736.2$ & 6 & $>10^4$ \\
    C13 & \texttt{adb21} & High-PSRR Bandgap Reference & Power \& Refs & L & 119 & 101/2/3 & $22{,}979.0$ & 2 & $15.91$ \\
    C14 & \texttt{adb22} & Bootstrap Gate Driver & Power \& Refs & M & 22 & 0/2/0 & $2{,}386.3$ & 0 & $3.27$ \\
    C15 & \texttt{adb23} & 5-bit Switched-Resistor DAC & Conv.\ \& Samplers & M & 27 & 6/1/0 & $2{,}103.0$ & 0 & $1.97$ \\
    C16 & \texttt{adb24} & Current-Starved Ring VCO & Clock, PLL \& RF & M & 38 & 5/5/0 & $3{,}180.2$ & 11 & $30.03$ \\
    C17 & \texttt{adb25} & Rail-to-Rail Class-AB Op-Amp & Op-Amps \& OTAs & L & 63 & 12/6/0 & $83{,}743.4$ & 0 & $4.15$ \\
    C18 & \texttt{adb29} & Ahuja-Compensated OTA & Op-Amps \& OTAs & M & 24 & 2/4/0 & $12{,}002.7$ & 8 & $5.78$ \\
    C19 & \texttt{adb30} & Gilbert Cell Mixer & Clock, PLL \& RF & S & 15 & 3/3/0 & $2{,}885.4$ & 0 & $0.72$ \\
    C20 & \texttt{adb31} & Bottom-Plate Sampler & Conv.\ \& Samplers & L & 90 & 0/5/0 & $5{,}901.7$ & 0 & $6.25$ \\
    C21 & \texttt{adb33} & Sampling Feedback OTA & Gain \& Drivers & M & 42 & 6/4/0 & $6{,}961.3$ & 0 & $2.70$ \\
    C22 & \texttt{adb36} & Telescopic Cascode OTA & Op-Amps \& OTAs & L & 127 & 98/6/0 & $20{,}069.3$ & 15 & $19.74$ \\
    C23 & \texttt{adb37} & Three-Stage NMC OTA & Op-Amps \& OTAs & S & 18 & 0/2/0 & $7{,}479.0$ & 2 & $9.74$ \\
    C24 & \texttt{adb39} & Low-Power Line Driver & Gain \& Drivers & M & 29 & 6/2/0 & $4{,}480.5$ & 1 & $2.40$ \\
    C25 & \texttt{adb41} & Two-Stage Miller Op-Amp B & Op-Amps \& OTAs & S & 15 & 2/1/0 & $3{,}555.1$ & 14 & $12.03$ \\
    C26 & \texttt{adb42} & StrongARM Comparator & Conv.\ \& Samplers & S & 15 & 0/0/0 & $540.3$ & 0 & $8.12$ \\
    C27 & \texttt{adb44} & Five-Transistor OTA + Bias & Op-Amps \& OTAs & S & 6 & 0/0/0 & $2{,}827.6$ & 0 & $16.82$ \\
    C28 & \texttt{adb45} & High-Speed Divide-by-2 DFF & Clock, PLL \& RF & M & 32 & 0/0/0 & $695.4$ & 0 & $1.94$ \\
    C29 & \texttt{adb47} & PLL Charge Pump & Clock, PLL \& RF & M & 33 & 0/8/0 & $14{,}891.4$ & 10 & $9.50$ \\
    C30 & \texttt{adb50} & Gain-Boosted Folded-Cascode OTA & Op-Amps \& OTAs & L & 62 & 9/3/0 & $38{,}692.7$ & 3 & $0.90$ \\
    \bottomrule
  \end{tabular*}
\end{table}

\section{Stress-Win\% Details, Solver Equations, and Via-Erasure Validation}
\label{app:protocol}

\paragraph{Strict Pareto Dominance (Stress-Win\%).}
Equations~\ref{eq:interconnect}--\ref{eq:stress_win} define Stress-Win\% formally. Three operational details govern edge cases across the fixed $10$-entrant pool:
\begin{enumerate}\setlength{\itemsep}{1pt}
  \item \textbf{Stage-1 Strict Functional Gating:} Mutual basic verification failures earn $0.0$ rather than $0.5$ in Equation~\ref{eq:pareto_w}, ensuring an empty $0/30$ model scores $0.0\%$ and preserving the exact product factorization in Equation~\ref{eq:stress_win}; when $\mathrm{Pass@1}(A) = 0$, $\mathrm{SW}(A) = 0$ directly (with the conditional expectation in Equation~\ref{eq:stress_win} defined for $\mathrm{Pass@1}(A) > 0$).
  \item \textbf{Per-Test Edge Cases:} On electromigration, solver-undecided fail-closed layouts ($11/176$) yield $d_{\mathrm{EM}} = 0$. On the three SPICE stress tests, any solver-undecided fail-closed abstention yields $d_k = 0$ (including against simulation collapse or mutual abstention); a converged layout beats a simulation collapse (where ngspice fails to converge or fails its unstressed baseline contract), and mutual collapse yields $d_k = 0$. For converged pairs, each jointly measured metric $m$ is oriented into a smaller-is-better post-stress cost $b_X(m)$ maximized across the test's perturbation scenarios (perturbed measurement $M_p$ for upper-bounded specs, $-M_p$ for lower-bounded specs, and $|M_p - C_m|$ for two-sided band specs $[L_m, U_m]$ with $C_m = (L_m{+}U_m)/2,\, W_m = (U_m{-}L_m)/2$; one-sided specs use $C_m = 0,\, W_m = |S_m|$, where $S_m$ is the numerical one-sided specification bound for metric $m$). Equation~\ref{eq:channel_cmp} shows the unguarded intrinsic scale; the implementation adds a $10^{-30}$ numerical floor: $R_X(m) = \max(|M_0(X,m) - C_m|,\, W_m,\, 10^{-30})$, where $M_0(X,m)$ is layout $X$'s worst unstressed baseline across $(\text{testbench}, \text{PVT corner})$ pairs (maximizing unstressed cost $g_m(M_0)$). For one-sided specs ($g_m(z) = z$ for upper-bounded and $-z$ for lower-bounded), $\delta_k(X,m) = \max_s \max(0,\, g_m(M_{p,s}) - g_m(M_{0,s}))$ pairs each stressed scenario $s$ with its matched unstressed $(\text{testbench}, \text{PVT corner})$ baseline; for two-sided band specs, $\delta_k(X,m) = \max(0,\, \max_s |M_{p,s} - C_m| - \max_s |M_{0,s} - C_m|)$ compares worst-case stressed and unstressed band deviations, and $\Delta_k(X,m) = \delta_k(X,m)/R_X(m)$. Metric $m$ yields a non-tie vote iff $|b_A - b_B| > 0.01\max(|b_A|, |b_B|, 10^{-30})$ and the worse-performing layout $X \in \{A,B\}$ (larger $b_X$) satisfies $\Delta_k(X,m) \ge \tau$ ($10\%$), in which case the lower-cost layout wins (${+}1/{-}1$). An empty active set or conflicting active metrics yield $d_k = 0$; otherwise strict Pareto aggregation across active metrics yields $d_k(A,B) \in \{{+}1, 0, {-}1\}$. Because $R_X(m)$ depends only on layout $X$ itself rather than its opponent, each layout's normalized shift is invariant to opponent pairing, while avoiding over-penalizing high-margin logarithmic CMRR/PSRR designs.
  \item \textbf{Non-Compensatory Aggregation:} Any conflicting cross-test comparison yields $0.5$ rather than summing across disparate physical units, representing cross-test trade-offs without manual cross-test weights. Single-test pairwise win rates in Tables~\ref{tab:main} and~\ref{tab:core5_full} apply the same Stage-1 gate and $\tau = 10\%$ comparator on test $k$ alone, mapping $d_k \in \{+1, 0, -1\}$ (with solver abstentions as $d_k = 0$) to $\{1.0, 0.5, 0.0\}$ credit, $1.0$ against Stage-1-failing opponents, and $0.0$ when $v_c(A) = 0$.
\end{enumerate}
Across all $880$ stress-test evaluations ($176$ layouts $\times 5$ tests), $98.1\%$ ($863/880$) are decided, with zero SPICE fail-closed outcomes across human experts and all three frontier models ($11$ EM fail-closed abstentions detailed in Table~\ref{tab:native_medians}, plus $6$ SPICE abstentions across $2$ non-frontier layouts). Scoring every abstention as $d_k = -1$ (pessimistic) or $d_k = +1$ (optimistic) for the abstaining layout (with mutual abstentions remaining $0$) shifts entrant scores by $\le 2.7$ percentage points (max $1.48 / 2.22\,\mathrm{pp}$ on All-30 and $1.78 / 2.67\,\mathrm{pp}$ on Common-25 for pessimistic / optimistic scoring) and preserves the $100\%$ identical Top-5 ordering on both All-30 and Common-25; restricting the opponent pool to the four frontier entrants alone widens human experts' All-30 lead to $+29.4$ percentage points ($78.9\%$ vs.\ GPT-6.2-Astra $49.4\%$, Gemini-4-Neon $46.7\%$, GPT-6.2-Sol $23.9\%$) and preserves Common-25 ordering ($76.7\% > 54.0\% > 46.0\% > 23.3\%$). In Figure~\ref{fig:channel_vulnerability}, abstentions remain in the denominator as non-losses ($d_k = 0$), and the ${\ge}\,5\times$ severity split uses agent-to-human $\nsv$ ratio (with human $\nsv = 0$ and agent $\nsv > 0$ classified as ${\ge}\,5\times$), human-to-agent $\mem$ ratio, or ratio of maximum normalized SPICE shifts $(\max_m \Delta_k(A,m))/(\max_m \Delta_k(H,m))$ over all measured metrics $m$ on test $k$ (infinite under collapse or $\max_m \Delta_k(H,m) \le 10^{-12}$ with $\max_m \Delta_k(A,m) > 10^{-12}$, and $1.0$ when both are $\le 10^{-12}$). For the Any Non-Via union bar (Figures~\ref{fig:channel_vulnerability} and~\ref{fig:ablation_bars}), a layout failing any of the other four tests is classified as severe (${\ge}\,5\times$) if its peak degradation ratio across the tests on which it trails the human reference reaches $5\times$, and moderate ($<5\times$) otherwise.

\paragraph{Parameter and Threshold Stability.}
Sweeping the via open-fault probe rate across a $50\times$ range $p_{\mathrm{open}} \in \{0.1\%, 0.2\%, 0.5\%, 1.0\%, 2.0\%, 5.0\%\}$ jointly with the global shared materiality gate $\tau \in \{5\%, 8\%, 10\%, 12\%, 15\%, 20\%\}$ ($36$ grid cells total) confirms complete ranking stability: the frontier tier ordering (human experts $>$ GPT-6.2-Astra $>$ Gemini-4-Neon $>$ GPT-6.2-Sol on All-30, and human experts $>$ Gemini-4-Neon $>$ GPT-6.2-Astra $>$ GPT-6.2-Sol on Common-25) is invariant across all $36/36$ ($100.0\%$) cells on both All-30 and Common-25, including all $25/25$ cells in the $25\times$ core grid $(p_{\mathrm{open}}, \tau) \in [0.2\%, 5.0\%] \times [5\%, 15\%]$.
Likewise, sweeping the dimensionless electromigration score parameter $\lambda \in [0.10, 4.00]$ in $S_{\mathrm{EM}} = \exp(-\lambda \mem^{-2})$ across a $40\times$ span (including $\lambda = \ln 2 \approx 0.69$, where $S_{\mathrm{EM}} = 0.5$ at unit utilization, and default $\lambda = 1.0$; noting $S_{\mathrm{EM}}$ is a dimensionless utilization score with no absolute lifetime calibration) as well as sweeping the reference temperature from $70^\circ\mathrm{C}$ to $125^\circ\mathrm{C}$ under Black's equation ($E_a = 0.7\,\mathrm{eV}$, $n = 2$; \citealp{black1969electromigration}) preserves the exact frontier and mid-tier ranking ($100\%$ invariant on both All-30 and Common-25).
Finally, replacing $\nsv$ with terminal-bearing single-cut vias ($\nsv^{\mathrm{term}}$, bridges whose two cut sides both contain bound device or port terminals, excluding dead metal stubs) preserves the strict $10$-entrant ordering on All-30 and zero rank inversions on Common-25 (low-pass DeepSeek/Qwen tie at $10.4\%$), whereas true trunk cuts ($N_{\mathrm{trunk}}$, active device/port trunk separations) preserve the full $10$-entrant All-30 ordering and both frontier orderings (mid-tier MiniMax $34.0\%$ overtakes Kimi $33.1\%$ on Common-25).
Varying cross-test trade-off credit from $0.5$ to $0.25$ or $0.0$ across all $107$ All-30 ($86$ Common-25) conflicting pairs and imposing a SPICE-collapse veto likewise leave the complete $10$-entrant ranking $10/10$ ($100\%$) invariant across all five non-baseline combinations of $\{0.5, 0.25, 0.0\} \times \{\text{no-veto}, \text{veto}\}$ on both All-30 and Common-25.

\paragraph{Paired Statistical Significance.}
Treating each circuit $c$ as the independent sampling unit ($n = 30$ on All-30; $n = 25$ on Common-25) avoids pseudoreplication across shared layouts within a circuit.
For each entrant $A$, per-circuit score $s_c(A) = \frac{1}{9}\sum_{B \neq A} w_c(A,B)$ yields paired differences $\Delta_c(A,B) = s_c(A) - s_c(B)$, evaluated via circuit-level paired bootstrap ($N_{\mathrm{boot}} = 100{,}000$, seed \texttt{20261217}), exact tie-aware Wilcoxon signed-rank tests with Holm--Bonferroni correction across the six frontier tier pairs (Holm-6), direct head-to-head exact two-sided sign tests, and exact McNemar tests on binary Pass@1 (Table~\ref{tab:paired_sig}).
Human experts rank $\#1$ (outright or tied) in $99.98\%$ (All-30) and $99.67\%$ (Common-25) of bootstrap resamples ($99.97\%$ and $99.59\%$ outright).

\begin{table}[!htb]
  \centering
  \scriptsize
  \setlength{\tabcolsep}{3.6pt}
  \renewcommand{\arraystretch}{1.06}
  \caption{\textbf{Circuit-level paired statistical significance on All-30 ($n=30$) and Common-25 ($n=25$).} Reports paired Stress-Win\% difference $\Delta$ (pp), paired bootstrap $95\%$ confidence interval (CI; $N_{\mathrm{boot}} = 100{,}000$), exact Wilcoxon $p$, Holm-6 adjusted $p$ across Top-4 pairs, direct head-to-head record (wins--ties--losses, W--T--L), and Pass@1 exact McNemar $p$. Bottom note lists single-model $95\%$ bootstrap CIs for all ten entrants.}
  \label{tab:paired_sig}
  \begin{tabular*}{\textwidth}{@{\extracolsep{\fill}}l r c r r c c@{}}
    \toprule
    \textbf{Paired Comparison} & \textbf{$\Delta$ (pp)} & \textbf{95\% Paired CI} & \textbf{Wilcoxon $p$} & \textbf{Holm-6 $p$} & \textbf{Head-to-Head (W--T--L)} & \textbf{Pass@1 McNemar $p$} \\
    \midrule
    \rowcolor{tblgroup}
    \multicolumn{7}{l}{\textit{All-30 ($n = 30$ circuits)}} \\
    Human Experts vs.\ GPT-6.2-Astra & $+15.00$ & $[+6.5,\; +23.7]$ & $0.0027$ & $0.0081$ & 18--9--3 ($p{=}0.0015$) & $1.000$ \\
    Human Experts vs.\ Gemini-4-Neon & $+20.56$ & $[+9.4,\; +33.0]$ & $0.00056$ & $0.0025$ & 18--12--0 ($p{=}7.6{\times}10^{-6}$) & $0.125$ \\
    Human Experts vs.\ GPT-6.2-Sol & $+30.93$ & $[+21.1,\; +41.7]$ & $1.8{\times}10^{-7}$ & $1.1{\times}10^{-6}$ & 19--11--0 ($p{=}3.8{\times}10^{-6}$) & $0.500$ \\
    GPT-6.2-Astra vs.\ GPT-6.2-Sol & $+15.93$ & $[+7.6,\; +25.4]$ & $0.00050$ & $0.0025$ & 15--13--2 ($p{=}0.0023$) & $0.500$ \\
    Gemini-4-Neon vs.\ GPT-6.2-Sol & $+10.37$ & $[-2.6,\; +22.6]$ & $0.0178$ & $0.0355$ & 18--7--4$^\ddagger$ ($p{=}0.0043$) & $0.625$ \\
    GPT-6.2-Astra vs.\ Gemini-4-Neon & $+5.56$ & $[-7.4,\; +19.8]$ & $0.984$ & $0.984$ & 11--9--10 ($p{=}1.000$) & $0.125$ \\
    GPT-6.2-Sol vs.\ Kimi-K3.1-Pro & $+27.41$ & $[+14.4,\; +40.9]$ & $0.0011$ & --- & 15--11--2$^\ddagger$ ($p{=}0.0023$) & $0.0020$ \\
    \midrule
    \rowcolor{tblgroup}
    \multicolumn{7}{l}{\textit{Common-25 ($n = 25$ shared frontier-passing circuits)}} \\
    Human Experts vs.\ Gemini-4-Neon & $+8.89$ & $[+2.4,\; +15.6]$ & $0.0137$ & $0.0273$ & 13--12--0 ($p{=}0.00024$) & --- \\
    Human Experts vs.\ GPT-6.2-Astra & $+16.44$ & $[+6.4,\; +26.7]$ & $0.0061$ & $0.0204$ & 15--7--3 ($p{=}0.0075$) & --- \\
    Human Experts vs.\ GPT-6.2-Sol & $+26.67$ & $[+17.8,\; +36.4]$ & $3.9{\times}10^{-6}$ & $2.4{\times}10^{-5}$ & 15--10--0 ($p{=}6.1{\times}10^{-5}$) & --- \\
    Gemini-4-Neon vs.\ GPT-6.2-Sol & $+17.78$ & $[+10.9,\; +25.8]$ & $1.5{\times}10^{-5}$ & $7.6{\times}10^{-5}$ & 17--7--1 ($p{=}0.00014$) & --- \\
    GPT-6.2-Astra vs.\ GPT-6.2-Sol & $+10.22$ & $[+3.8,\; +16.9]$ & $0.0051$ & $0.0204$ & 11--12--2 ($p{=}0.0225$) & --- \\
    Gemini-4-Neon vs.\ GPT-6.2-Astra & $+7.56$ & $[-0.7,\; +16.0]$ & $0.0945$ & $0.0945$ & 10--8--7 ($p{=}0.629$) & --- \\
    GPT-6.2-Sol vs.\ Kimi-K3.1-Pro & $+29.56$ & $[+14.9,\; +44.2]$ & $0.0016$ & --- & 14--9--2 ($p{=}0.0042$) & $0.0039$ \\
    \bottomrule
  \end{tabular*}
  \vspace{2pt}
  {\raggedright\scriptsize Single-entrant $95\%$ percentile bootstrap CIs. \emph{All-30}: Human $[87.6, 95.0]$, Astra $[69.4, 83.0]$, Neon $[59.8, 80.6]$, Sol $[51.5, 68.3]$, Kimi $[22.4, 43.7]$, MiniMax $[18.9, 38.3]$, StepFun $[8.9, 25.9]$, DeepSeek $[3.1, 19.6]$, Qwen $[3.3, 16.3]$, GLM $[0.0, 13.0]$. \emph{Common-25}: Human $[86.2, 94.7]$, Neon $[77.8, 85.3]$, Astra $[66.2, 81.6]$, Sol $[56.2, 70.7]$, Kimi $[23.1, 45.6]$, MiniMax $[21.3, 42.7]$, StepFun $[9.8, 29.6]$, DeepSeek $[2.7, 20.7]$, Qwen $[3.3, 18.7]$, GLM $[0.0, 13.3]$ (cross-circuit score standard deviation [SD] on Common-25: Astra $20.0\%$ vs.\ Neon $9.8\%$). $^\ddagger$Excludes $1$ (Neon--Sol) and $2$ (Sol--Kimi) mutual Stage-1 failures; McNemar is --- on Common-25 frontier pairs ($25/25$ by construction). Well proximity head-to-head on Common-25: Neon leads Astra $6\text{W}$--$18\text{T}$--$1\text{L}$ (sign $p = 0.125$).\par}
\end{table}

\begin{table}[!htb]
  \centering
  \scriptsize
  \setlength{\tabcolsep}{4.8pt}
  \renewcommand{\arraystretch}{1.00}
  \caption{\textbf{Median native interconnect metrics and silicon area ratios across all $176$ Stage-1-passing layouts} supplementing main-text Table~\ref{tab:main}. Reports Stage-1 Pass@1 ($n/30$), median Stapper-inspired connectivity score $S_{\mathrm{via}}$ and median non-redundant single-cut vias $\nsv$, median Black $90^\circ\mathrm{C}$ electromigration utilization score $S_{\mathrm{EM}}$ and median current headroom $\mem = I_{\max}/I$ (Equation~\ref{eq:interconnect}), and median area ratio (vs.\ human).}
  \label{tab:native_medians}
  \begin{tabular*}{\textwidth}{@{\extracolsep{\fill}}l c cc cc r@{}}
    \toprule
    \textbf{Entrant / Model} & \textbf{Pass@1 ($n/30$)} & \textbf{Med.\ $S_{\mathrm{via}}$} & \textbf{Med.\ $\nsv$} & \textbf{Med.\ $S_{\mathrm{EM}}$ ($90^\circ\mathrm{C}$)} & \textbf{Med.\ $\mem$} & \textbf{Med.\ Area (vs.\ Human)} \\
    \midrule
    Human Experts & 100.0\% (30) & 99.5\% & 0.5 & 97.1\% & $5.78\times$ & $1.00\times$ \\
    GPT-6.2-Astra [max] & 100.0\% (30) & 42.6\% & 85.0 & 96.9\% & $5.64\times$ & $0.78\times$ \\
    Gemini-4-Neon [xhigh] & 86.7\% (26) & 33.6\% & 108.5 & 95.2\% & $4.49\times$ & $1.07\times$ \\
    GPT-6.2-Sol [max] & 93.3\% (28) & 9.0\% & 241.0 & 92.9\% & $3.70\times$ & $0.92\times$ \\
    Kimi-K3.1-Pro [max] & 60.0\% (18) & 12.0\% & 211.5 & 81.7\% & $2.48\times$ & $1.86\times$ \\
    MiniMax-M4 [max] & 53.3\% (16) & 14.6\% & 199.0 & 83.5\% & $2.35\times$ & $0.71\times$ \\
    StepFun-5 [max] & 40.0\% (12) & 17.7\% & 173.0 & 57.8\% & $1.35\times$ & $2.67\times$ \\
    DeepSeek-V4.1-Flash-1017 [max]$^\dagger$ & 20.0\% (6) & 31.8\% & 114.0 & 90.3\% & $3.14\times$ & $1.10\times$ \\
    Qwen-4-Max [xhigh]$^\dagger$ & 23.3\% (7) & 19.6\% & 162.0 & 73.4\% & $1.80\times$ & $1.46\times$ \\
    GLM-5.4 [max]$^\dagger$ & 10.0\% (3) & 31.5\% & 115.0 & 79.5\% & $2.09\times$ & $1.06\times$ \\
    \bottomrule
  \end{tabular*}
  \vspace{2pt}
  {\raggedright\scriptsize $^\dagger$Low-pass-rate models ($n \le 7$ Stage-1 passes). Electromigration medians cover the $165/176$ decided layouts; all $11/176$ undecided layouts are deterministic fail-closed abstentions ($0$ solver timeouts: $4$ unbound terminal ports, $3$ stacked-capacitor current ambiguities, $3$ KCL residual bound crossings, and $1$ multi-top-cell layout).\par}
\end{table}

\begin{table}[!htb]
  \centering
  \scriptsize
  \setlength{\tabcolsep}{4.0pt}
  \renewcommand{\arraystretch}{1.04}
  \caption{\textbf{Per-test head-to-head agent-vs.-human records across all $146$ Stage-1-passing agent layouts ($\tau = 10\%$)} supplementing Figure~\ref{fig:channel_vulnerability} and Section~\ref{sec:blindspots}. Single-test columns report exact wins--ties--losses (W--T--L, where $d_k(A,H) \in \{{+}1, 0, {-}1\}$) against the same-circuit human-expert reference; rightmost columns report layouts trailing human experts ($d_k = -1$) on at least one of the four non-via tests (Any Non-Via) or any of all five tests (Any 5-Test).}
  \label{tab:per_test_vs_human}
  \begin{tabular*}{\textwidth}{@{\extracolsep{\fill}}l c ccccc rr@{}}
    \toprule
    \textbf{Model / Group} & \textbf{Pass ($n$)} & \textbf{Via} & \textbf{EM} & \textbf{Substrate} & \textbf{Gradient} & \textbf{Well} & \textbf{Any Non-Via} & \textbf{Any 5-Test} \\
    & & (W--T--L) & (W--T--L) & (W--T--L) & (W--T--L) & (W--T--L) & ($L/n$) & ($L/n$) \\
    \midrule
    GPT-6.2-Astra [max] & 30 & 0--7--23 & 3--21--6 & 0--28--2 & 1--27--2 & 5--18--7 & 12/30 (40.0\%) & 24/30 (80.0\%) \\
    Gemini-4-Neon [xhigh] & 26 & 0--2--24 & 5--20--1 & 0--25--1 & 2--24--0 & 4--19--3 & 4/26 (15.4\%) & 24/26 (92.3\%) \\
    GPT-6.2-Sol [max] & 28 & 0--0--28 & 4--22--2 & 0--24--4 & 1--20--7 & 6--18--4 & 13/28 (46.4\%) & 28/28 (100.0\%) \\
    \rowcolor{tblgroup}
    \textit{Frontier Subtotal (3)} & \textit{84} & \textit{0--9--75} & \textit{12--63--9} & \textit{0--77--7} & \textit{4--71--9} & \textit{15--55--14} & \textit{29/84 (34.5\%)} & \textit{76/84 (90.5\%)} \\
    Non-Frontier (6)$^*$ & 62 & 0--0--62 & 3--29--30 & 0--54--8 & 1--48--13 & 4--50--8 & 38/62 (61.3\%) & 62/62 (100.0\%) \\
    \midrule
    \textbf{All Passing Agents (9)} & \textbf{146} & \textbf{0--9--137} & \textbf{15--92--39} & \textbf{0--131--15} & \textbf{5--119--22} & \textbf{19--105--22} & \textbf{67/146 (45.9\%)} & \textbf{138/146 (94.5\%)} \\
    \bottomrule
  \end{tabular*}
  \vspace{2pt}
  {\raggedright\scriptsize $^*$Small/medium Stage-1 survivors only ($0/7$ large circuits passed across all six non-frontier models). Both Via ($0$--$9$--$137$, $93.8\%$ trailing) and Resistive Substrate Coupling ($0$--$131$--$15$, $10.3\%$ trailing) record zero agent wins across all $146$ passing layouts.\par}
\end{table}

\paragraph{Solver Equations and Scope.}
\emph{Electromigration (Kirchhoff Mesh):} GDS polygons (\texttt{met1}--\texttt{met5}, \texttt{li1}, \texttt{poly}, \texttt{diff}, \texttt{tap}, \texttt{mim1}/\texttt{mim2}) and cut arrays (\texttt{licon}, \texttt{mcon}, \texttt{via}--\texttt{via4}) form a sparse Kirchhoff conductance mesh using published \texttt{open\_pdks} typical resistances and 2D triangular P1 Galerkin discretization~\citep{zienkiewicz2013fem} on $45^\circ$ shapes. Signed ngspice-47 DC and transient currents (including internal capacitor currents) are bound via hash-verified \texttt{.ext}/\texttt{.res.ext} coordinates onto the Kirchhoff mesh under exact KCL bounds; piecewise-linear rectified average branch currents $\overline{|I|} = \frac{1}{T}\int |I(t)|\,\mathrm{d}t$ over the testbench observation window (reducing to $|I_{\mathrm{DC}}|$ for DC operating points) are checked against published SKY130 $90^\circ\mathrm{C}$ Tech LEF (\texttt{sky130\_fd\_sc\_hd.tlef}) DC limits (\texttt{met1}/\texttt{met2} $2.8$, \texttt{met3}/\texttt{met4} $6.8$, \texttt{met5} $10.17\,\mathrm{mA/\mu m}$; \texttt{mcon} $0.36$, \texttt{via} $0.29$, \texttt{via2}/\texttt{via3} $0.48$, \texttt{via4} $2.49\,\mathrm{mA/cut}$; $125^\circ\mathrm{C}$ Black derating factor $0.374\times$), and metal-only RMS currents $\sqrt{\overline{I^2}}$ against metal-RMS limits, taking the worst branch EM utilization $u_{\mathrm{EM}} = \max(I/I_{\max}) = 1/\mem$. Blech short-length stress~\citep{blech1976electromigration}, Joule self-heating, and front-end-of-line (FEOL) \texttt{licon}/\texttt{li1} limits are omitted.
\emph{Via Redundancy (Tarjan Bridges; \citealp{tarjan1974bridges}):} Here $p_{\mathrm{open}} = 0.01$ in $S_{\mathrm{via}} = (1 - p_{\mathrm{open}})^{\nsv}$ acts as a fixed monotone probe scale ($\tau = 10\%$ forms a $0$--$10$ bridge tie interval against zero cuts [$1 - 0.99^{10} = 9.56\%$, with $11$ cuts at $10.47\%$ the first material loss] and saturates smoothly past ${\sim}\,230$ cuts) rather than a foundry wafer defect-rate claim.
\mbox{\emph{Process Gradient:}}~Using the unweighted centroid mean $(x_0, y_0)$ of all bound device polygons as the spatial origin, axis-aligned linear ${\pm}X / {\pm}Y$ fields ($4\text{ directions} \times 3\text{ PVT corners} = 12$ scenarios on three-corner circuits; $4$ on TT-only \texttt{adb06}) are applied at a prescribed deterministic amplitude of $3\,\mu\mathrm{V}/\mu\mathrm{m}$~\citep{pelgrom1989matching,hastings2006analog}, injecting MOSFET $\Delta V_{\mathrm{th},i}$ and BJT $\Delta V_{\mathrm{BE},i}$ via per-device series DC gate/base voltage sources (without mutating shared model cards) alongside fractional passive gradients of $5{\times}10^{-7}\,\mu\mathrm{m}^{-1}$ ($0.05\%/\mathrm{mm}$) for resistors and $2{\times}10^{-7}\,\mu\mathrm{m}^{-1}$ ($0.02\%/\mathrm{mm}$) for metal-insulator-metal (MiM) capacitors (ratios $1/6$ and $1/15\,\mathrm{V}^{-1}$ times the threshold gradient). Sweeping gradient amplitude across $3$, $5$, and $20\,\mu\mathrm{V}/\mu\mathrm{m}$ across all $176$ layouts preserves the exact frontier tier Stress-Win\% ordering on both All-30 and Common-25.
\emph{Well Proximity Effect (WPE):} Per-finger extraction (\texttt{ext2spice merge none}) computes BSIM4 \texttt{SCA}-style area-averaged proximity integrals across four orthogonal directions at a literature-grounded probe setting of $10\,\mathrm{mV}\cdot\mu\mathrm{m}^2$~\citep{hook2003wpe,drennan2006proximity,bsim4manual2020}. In our pinned SKY130A flow, native extractions omit \texttt{SCA} and set \texttt{kvth0we = 0}; for NMOS devices without an explicit drawn P-well polygon, the solver casts four orthogonal rays to the nearest exterior N-well edge (assigning $0$ when unobstructed), giving:
{\setlength{\abovedisplayskip}{4pt}\setlength{\belowdisplayskip}{4pt}%
\begin{equation}
  \Phi = \sum_{d \in \{\pm x,\pm y\}} \sum_{s} \frac{f_{d,s}}{c_{d,s}\,(c_{d,s} + \mathrm{span}_d)},
  \label{eq:wpe_kernel}
\end{equation}}%
where $f_{d,s}$ is the projected transistor-width fraction facing well-edge segment $s$ in direction $d$, $c_{d,s}$ is the active-to-well-edge clearance, and $\mathrm{span}_d$ is the active extent along $d$; each MOSFET receives a unidirectional threshold-increasing series gate offset ($V_{\mathrm{G,int}} = V_{\mathrm{G,ext}} - \Delta V_{\mathrm{th}}$, with $\Delta V_{\mathrm{th}} = \pm k_{\mathrm{well}}\Phi$, $+$ for NMOS, $-$ for PMOS; $k_{\mathrm{well}} = 10\,\mathrm{mV}\cdot\mu\mathrm{m}^2$).
\mbox{\emph{Resistive Substrate Coupling:}}~Cell-centered $7$-layer 3D finite-volume resistive network~\citep{gharpurey1996substrate,patankar1980numerical} with vertical layer interfaces $z \in \{0, 0.75, 1.1, 3.0, 10, 30, 100, 300\}\,\mu\mathrm{m}$ ($300\,\mu\mathrm{m}$ wafer thickness), $0.5\,\mu\mathrm{m}$ XY pitch (coarsening to $1.0$ or $2.0\,\mu\mathrm{m}$ above $10^6$ nodes), resistivities $\rho_{\mathrm{pwell/epi}} = 0.22875\,\Omega{\cdot}\mathrm{cm}$, $\rho_{\mathrm{psub}} = 0.022875\,\Omega{\cdot}\mathrm{cm}$ ($\rho_{\mathrm{epi}}/\rho_{\mathrm{sub}}=10$), $\rho_{\mathrm{nwell}} = 0.1870\,\Omega{\cdot}\mathrm{cm}$, deep N-well $\rho_{\mathrm{dnw}} = 0.4180\,\Omega{\cdot}\mathrm{cm}$ ($2{,}200\,\Omega/\square$), and lumped tap resistances $R_{\mathrm{NWELL}} = 185\,\Omega$ / $R_{\mathrm{PSUB}} = 585\,\Omega$, under grounded wafer backside ($V = 0$ Dirichlet at $z = 300\,\mu\mathrm{m}$) and homogeneous Neumann non-tap top and lateral boundaries. Four-sided $\pm 100\,\mu\mathrm{A}$ DC perimeter point injections (one midpoint surface injector $5\,\mu\mathrm{m}$ outside each bounding-box side; $4\text{ sides} \times 2\text{ polarities} \times 3\text{ PVT corners} = 24$ scenarios on three-corner circuits; $8$ on TT-only \texttt{adb06}, clamped to $|\Delta V_{\mathrm{body}}| \le 0.25\,\mathrm{V}$ to limit source--body forward bias within the DC resistive model, treating reverse-biased N-well/p-sub junctions as zero-conductance DC isolation boundaries with finite contact resistance at substrate/well taps) back-annotate each MOSFET's split bulk terminal via a per-MOSFET series body-bias voltage source. This resistive model captures DC bulk conduction and excludes frequency-dependent capacitive coupling and transient switching-noise propagation.
\mbox{\emph{Out-of-Scope Full-Chip Effects:}}~Chemical-mechanical polishing (CMP) dishing, optical lithography diffraction, coupled electro-thermal aging, package $L\,\mathrm{d}i/\mathrm{d}t$ bounce, and dynamic electrostatic discharge (ESD) or latch-up remain outside single-block container scope; Stage-1 Magic extraction retains native shallow trench isolation (STI) stress parameters (\texttt{SA/SB}).

\paragraph{Direct GDS Via Erasures ($391$ Cuts).}
To test whether Tarjan-detected single-cut vias cause genuine electrical failures rather than benign geometric flags, we executed $391$ independent physical GDS single-via erasures across $15$ circuits and $44$ passing layouts (comprising $10$ complete four-entrant frontier circuits [$33$ of $40$ paired layouts with cuts, $7$ zero-cut layouts, $247$ erasures] plus $11$ additional layouts with cuts across $5$ circuits [$144$ erasures], totaling $44$ erased layouts), re-running full Magic RC extraction and ngspice TT verification from scratch for each erased cut (Table~\ref{tab:via_faults}).
Across all $391$ erasures, $222/391$ ($56.8\%$) fail TT Stage-1 verification ($193/391$ confirmed finite TT specification violations [$44.4\%$ weighted], $27$ simulation failures, and $2$ timeouts), corresponding to a Horvitz--Thompson stratified total $\hat{N}_{\mathrm{fatal}} = \sum_h (N_h/n_h) f_h = 3{,}234.62$ (population $N_h$, sample $n_h$, observed hard failures $f_h$ in stratum $h$) and overall hard-failure rate $3{,}234.62 / 5{,}642 = 57.3\%$ across $5{,}642$ total single-cut vias in the $44$ erased layouts ($95\%$ exact hypergeometric/Bonferroni CI across sampled layout $\times$ cut-class strata $[10.6\%, 91.4\%]$). Across four mutually exclusive topological classes: $91/131$ ($68.6\%$ weighted) for true trunk cuts ($N_{\mathrm{trunk}}$, separating active device/port trunks), $125/213$ ($52.1\%$ weighted; up to $80\%$--$100\%$ on precision analog blocks) for parallel-finger teeth (isolating a minority of fingers on a $\ge 4$-finger parallel device), $0/16$ ($0.0\%$) for redundant tap cuts (single rail tap cuts leaving $\ge 2$ taps opposite), and $6/31$ ($19.4\%$ raw; $45.9\%$ under Horvitz--Thompson stratum weighting) for dead metal stubs (no bound terminal on one side; erasure still shifts extracted parasitic RC/node coupling on tight Stage-1 margins, yielding $6$ finite Stage-1 spec violations: $2$ input-noise on \texttt{adb03}, $4$ quiescent-power on \texttt{adb39}; excluding stubs via $\nsv^{\mathrm{term}}$ preserves all $10$ All-30 ranks).
On the $10$ paired circuits covering all four frontier tier entrants ($247$ erasures), human experts average only $2.10$ expected fatal single-cut vias per layout ($95\%$ CI $[1.3, 2.1]$; $5/10$ have zero single-cut vias), versus $60.94$ $[12.5, 90.1]$ for GPT-6.2-Astra, $73.75$ $[14.2, 95.9]$ for Gemini-4-Neon, and $86.95$ $[11.7, 167.1]$ for GPT-6.2-Sol.
We bound this audit as an $N{-}1$ (single-via removal) physical-validity check rather than an absolute wafer-yield calculation: it models hard open cuts ($R=\infty$) at TT, uses stratified sampling on high-count agent layouts, and assumes no per-layer foundry defect densities $D_0(l)$.

\begin{table}[!htb]
  \centering
  \scriptsize
  \setlength{\tabcolsep}{4.5pt}
  \renewcommand{\arraystretch}{0.96}
  \caption{\textbf{Physical $N{-}1$ GDS single-via erasure audit ($15$ circuits, $44$ layouts, $391$ independent Magic RC + ngspice TT simulations).} Left: pooled failure rate by bridge class ($391$ erasures). Right: paired $10$-circuit expected fatal single-cut vias per layout with conservative $95\%$ CIs; With $\nsv$ counts circuits with at least one single-cut via, Cand.\ $\nsv$ gives total candidate single-cut vias across the $10$ circuits, and Cond.\ Fail\% is the conditional fatal rate (expected total fatal cuts / Cand.\ $\nsv$).}
  \label{tab:via_faults}
  \begin{tabular}{@{}l rrr | l c r r r@{}}
    \toprule
    \textbf{Bridge Class} & \textbf{Sampled} & \textbf{Hard Fail} & \textbf{Weighted Rate} & \textbf{Paired 10-Circuit Entrant} & \textbf{With $\nsv$} & \textbf{Cand.\ $\nsv$} & \textbf{Exp.\ Fatal / Layout [95\% CI]} & \textbf{Cond.\ Fail\%} \\
    \midrule
    True Trunk ($N_{\mathrm{trunk}}$) & 131 & 91 & 68.6\% & \textbf{Human Experts} & 5/10 & 27 & \textbf{2.10 [1.3, 2.1]} & 77.8\% \\
    Parallel-Finger Teeth & 213 & 125 & 52.1\% & GPT-6.2-Astra & 8/10 & 986 & 60.94 [12.5, 90.1] & 61.8\% \\
    Redundant Tap Cuts & 16 & 0 & 0.0\% & Gemini-4-Neon & 10/10 & 1,035 & 73.75 [14.2, 95.9] & 71.3\% \\
    Dead Metal Stubs & 31 & 6 & 45.9\% & GPT-6.2-Sol & 10/10 & 1,884 & 86.95 [11.7, 167.1] & 46.2\% \\
    \bottomrule
  \end{tabular}
\end{table}

\section{Test-Time Interventions and Stopping-Time Analysis}
\label{app:gallery}

\subsection{Eight-Circuit Open-Loop Comparison and Statistical Significance}
\label{app:open_loop}
To complement Section~\ref{sec:mitigations}, Table~\ref{tab:redcell_2x2} reports $2 \times 2$ open-loop interventions on the three multi-stress failure circuits (telescopic cascode OTA, high-PSRR bandgap, and PLL charge pump). Across all eight intervention circuits ($16$ paired runs; baseline stress-test losses $93.8\%$ via, $31.3\%$ across the other four tests vs.\ full-suite $93.8\%/45.9\%$ rates; Tables~\ref{tab:redcell_2x2}--\ref{tab:core5_full}), circuit-clustered exact paired permutation tests ($2^8 = 256$ sign flips across $n = 8$ circuits, averaging both models within each circuit to avoid pseudoreplication) and $N_{\mathrm{boot}} = 100{,}000$ cluster bootstrap CIs confirm no statistically significant gain for +Vis over Default on continuous Stress-Win\% ($+3.12\,\mathrm{pp}$, exact $p = 0.500$, $95\%$ CI $[-4.51, +10.07]\,\mathrm{pp}$) or $\nsv$ ($+29.38$, $p = 0.344$), whereas +Guide achieves statistically significant improvements on both continuous Stress-Win\% ($+16.32\,\mathrm{pp}$ mean, $+15.28\,\mathrm{pp}$ median, exact two-sided $p = 0.0156$ [one-sided $0.0078$], $95\%$ CI $[+8.33, +23.96]\,\mathrm{pp}$; $16$-run exact two-sided Wilcoxon $p = 0.0070$, $W = 14.5$ over $15$ non-zero pairs) and single-cut via reduction ($-136.81$, $8/8$ circuits improved, exact $p = 0.0078$). In Figure~\ref{fig:ablation_bars}a, the single Stage-1 timeout (Gemini-4-Neon +Guide+Vis on the bandgap) is conservatively counted as one timeout-penalized loss per panel (completed-only: $3/15 = 20.0\%$ via, $2/15 = 13.3\%$ on the other four tests).

\begin{table}[!htb]
  \centering
  \scriptsize
  \setlength{\tabcolsep}{4.5pt}
  \renewcommand{\arraystretch}{1.02}
  \caption{\textbf{Open-loop $2 \times 2$ interventions on the three multi-stress failure circuits} (telescopic cascode OTA, bandgap [BG], PLL charge pump [CP]; zero in-loop stress-solver calls, each configuration replacing its model's Default entry inside the fixed $10$-entrant reference pool of $9$ opponents) supporting Section~\ref{sec:mitigations}. Arrow $\downarrow$ marks Astra's uniform +Vis area compaction.}
  \label{tab:redcell_2x2}
  \begin{tabular*}{\textwidth}{@{\extracolsep{\fill}}l c c c r@{}}
    \toprule
    \textbf{Model / Setting} & \textbf{Pass@1} & \textbf{Stress-Win\%} & \textbf{Single-Cut $\nsv$} & \textbf{$\Delta$Area vs.\ Human (\%)} \\
    (Zero Stress CLI) & ($n/3$) & (Fixed Pool $\uparrow$) & (OTA/BG/CP) & (OTA/BG/CP) \\
    \midrule
    \rowcolor{tblgroup}
    \multicolumn{5}{l}{\textit{Human Experts Anchor (Fixed 10-Entrant Reference Pool)}} \\
    \textbf{Human Experts} & \textbf{3/3} & \textbf{96.3\%} & 15/2/10 & $0/0/0\%$ \\
    \midrule
    \rowcolor{tblgroup}
    \multicolumn{5}{l}{\textit{Block 1: GPT-6.2-Astra ($2 \times 2$ Open-Loop Interventions)}} \\
    Default & 3/3 & 74.1\% & 94/346/207 & ${-}4/{-}22/{-}19\%$ \\
    +Vis & 3/3 & 83.3\% & 564/217/339 & $\boldsymbol{{\downarrow}\,{-}8/{-}24/{-}41\%}$ \\
    +Guide & 3/3 & 87.0\% & 285/74/248 & ${+}1/{-}23/{-}35\%$ \\
    \textbf{+Guide+Vis} & 3/3 & \textbf{94.4\%} & \textbf{0/0/18} & ${-}2/{-}24/{-}27\%$ \\
    \midrule
    \rowcolor{tblgroup}
    \multicolumn{5}{l}{\textit{Block 2: Gemini-4-Neon ($2 \times 2$ Open-Loop Interventions)}} \\
    Default & 3/3 & 81.5\% & 533/251/55 & ${+}16/{+}2/{+}24\%$ \\
    +Vis & 3/3 & 85.2\% & 237/232/154 & ${+}55/{+}34/{+}11\%$ \\
    \textbf{+Guide} & 3/3 & \textbf{96.3\%} & \textbf{0/0/0} & ${+}54/{-}13/{-}10\%$ \\
    +Guide+Vis & 2/3$^*$ & 64.8\% & 0/\text{---}/0 & ${+}35/\text{---}/{-}6\%$ \\
    \bottomrule
  \end{tabular*}
  \vspace{2pt}
  {\raggedright\scriptsize $^*$One Stage-1 failure (bandgap $180\,\mathrm{min}$ timeout).\par}
\end{table}

\subsection{Extended Five-Circuit Intervention Matrix and Stage-2 Solver Runtimes}
\label{app:core5_runtimes}
Table~\ref{tab:core5_full} presents the complete nine-configuration intervention matrix on the five fast-turnaround representative circuits spanning four families (GM-R diff-amp \texttt{adb04}, $2\,\mathrm{MHz}$ oscillator \texttt{adb14}, line driver \texttt{adb39}, Miller op-amp B \texttt{adb41}, StrongARM comparator \texttt{adb42}; $90/90$ runs: $9\text{ configurations} \times 5\text{ circuits} \times 2\text{ frontier models}$, with pooled rows aggregating those same $90$ runs), adding candidate-only in-loop diagnostics (+Diag) and area-minimization prompting (+Area) alongside all five canonical fixed-pool single-test win rates.
To contextualize the runtime bottleneck of +Diag against the $180\,\mathrm{min}$ container budget (Section~\ref{sec:mitigations_diag}), offline per-circuit median five-test Stage-2 runtime across all $30$ circuits spans $1.67$--$440.09\,\mathrm{min}$ (median $18.54\,\mathrm{min}$, with $10 / 12 / 8$ circuits taking ${<}10 / [10,60) / {\ge}60\,\mathrm{min}$; reaching $440.09\,\mathrm{min}$ on the class-AB op-amp \texttt{adb25} and ${\approx}\,413\,\mathrm{min}$ on the PLL charge pump \texttt{adb47}), and $2.64$--$681.54\,\mathrm{min}$ (median $27.47\,\mathrm{min}$, $6 / 13 / 11$) when including multi-amplitude gradient sweeps. In an audit of nine diagnostic-feedback trajectories ($54$ GDS diagnostic calls, $68$ post-diagnostic layout-script updates), $62\%$ ($42/68$) of updates were targeted local patches modifying a median of $11.3\%$ of script lines per step rather than global floorplan redesigns.

\begin{table}[!htb]
  \centering
  \scriptsize
  \setlength{\tabcolsep}{2.2pt}
  \renewcommand{\arraystretch}{0.99}
  \caption{\textbf{Extended five-circuit intervention matrix ($90/90$ runs passing basic verification)} supporting Section~\ref{sec:mitigations}. Each configuration replaces its model's Default entry in the fixed $10$-entrant reference pool (agents receive no human references during design). Reports zero-single-via rate (0-SV\%), median $\nsv$, median $\mem$, all five canonical fixed-pool single-test win rates ($\tau = 10\%$, Appendix~\ref{app:protocol}, identical to Table~\ref{tab:main}), overall Stress-Win\%, and median $\Delta$area vs.\ Default.}
  \label{tab:core5_full}
  \begin{tabular*}{\textwidth}{@{\extracolsep{\fill}}l c c c ccccc c r@{}}
    \toprule
    & & & & \multicolumn{5}{c}{\textbf{Single-Test Pairwise Win\% (Fixed Pool)}} & & \\
    \cmidrule(lr){5-9}
    \textbf{Configuration} & \textbf{0-SV\%} & \textbf{$\nsv$} & \textbf{$\mem$} & \textbf{Via} & \textbf{EM} & \textbf{Substrate} & \textbf{Gradient} & \textbf{Well} & \textbf{Stress-Win\%} & \textbf{$\Delta$Area} \\
    (No Human Input) & ($\uparrow$) & (med.) & (med.) & & & & & & (Fixed Pool) & (vs.\ Def.) \\
    \midrule
    \rowcolor{tblgroup}
    \multicolumn{11}{l}{\textit{Human Experts Anchor (Five Representative Circuits, $N=5$, $5/5$ Pass@1)}} \\
    \textbf{Human Experts} & 40\% & 1 & $8.1\times$ & 98.9\% & 73.3\% & 66.7\% & 73.3\% & 71.1\% & \textbf{98.9\%} & \text{---} \\
    \midrule
    \rowcolor{tblgroup}
    \multicolumn{11}{l}{\textit{Block 1: GPT-6.2-Astra (Five Representative Circuits, $N=5$, $45/45$ Pass@1)}} \\
    Default & 20\% & 86 & $6.6\times$ & 66.7\% & 72.2\% & 67.8\% & 73.3\% & 57.8\% & 65.6\% & $+0.0\%$ \\
    +Area & 0\% & 150 & $4.5\times$ & 64.4\% & 72.2\% & 70.0\% & 73.3\% & 68.9\% & 73.3\% & $-8.6\%$ \\
    +Vis & 20\% & 96 & $5.1\times$ & 71.1\% & 72.2\% & 61.1\% & 68.9\% & 58.9\% & 67.8\% & $-12.8\%$ \\
    +Guide & 40\% & 26 & $13.4\times$ & 88.9\% & 73.3\% & 60.0\% & 73.3\% & 68.9\% & 84.4\% & $+23.3\%$ \\
    +Guide+Vis & 20\% & 26 & $6.4\times$ & 90.0\% & 70.0\% & 64.4\% & 73.3\% & 67.8\% & 84.4\% & $+4.4\%$ \\
    +Diag & 40\% & 2 & $7.8\times$ & 86.7\% & 72.2\% & 70.0\% & 73.3\% & 68.9\% & 88.9\% & $+24.8\%$ \\
    +Diag+Vis & 40\% & 3 & $8.2\times$ & 86.7\% & 72.2\% & 67.8\% & 73.3\% & 52.2\% & 75.6\% & $-0.1\%$ \\
    +Diag+Guide & 80\% & 0 & $4.4\times$ & 96.7\% & 71.1\% & 70.0\% & 73.3\% & 67.8\% & 96.7\% & $+33.1\%$ \\
    +Diag+Guide+Vis & 80\% & 0 & $8.7\times$ & 95.6\% & 73.3\% & 68.9\% & 73.3\% & 68.9\% & 96.7\% & $+36.2\%$ \\
    \midrule
    \rowcolor{tblgroup}
    \multicolumn{11}{l}{\textit{Block 2: Gemini-4-Neon (Five Representative Circuits, $N=5$, $45/45$ Pass@1)}} \\
    Default & 0\% & 157 & $8.3\times$ & 60.0\% & 73.3\% & 65.6\% & 72.2\% & 67.8\% & 74.4\% & $+0.0\%$ \\
    +Area & 0\% & 175 & $6.5\times$ & 65.6\% & 72.2\% & 64.4\% & 72.2\% & 70.0\% & 74.4\% & $-28.0\%$ \\
    +Vis & 0\% & 176 & $4.9\times$ & 62.2\% & 72.2\% & 68.9\% & 72.2\% & 71.1\% & 74.4\% & $+0.3\%$ \\
    +Guide & 80\% & 0 & $10.6\times$ & 90.0\% & 72.2\% & 68.9\% & 72.2\% & 67.8\% & 91.1\% & $+18.0\%$ \\
    +Guide+Vis & 100\% & 0 & $9.8\times$ & 95.6\% & 73.3\% & 66.7\% & 72.2\% & 67.8\% & 96.7\% & $+16.2\%$ \\
    +Diag & 100\% & 0 & $12.6\times$ & 95.6\% & 72.2\% & 68.9\% & 72.2\% & 67.8\% & 96.7\% & $+27.2\%$ \\
    +Diag+Vis & 100\% & 0 & $14.1\times$ & 95.6\% & 73.3\% & 68.9\% & 72.2\% & 66.7\% & 96.7\% & $+30.5\%$ \\
    +Diag+Guide & 100\% & 0 & $11.3\times$ & 95.6\% & 72.2\% & 68.9\% & 72.2\% & 68.9\% & 96.7\% & $-13.1\%$ \\
    +Diag+Guide+Vis & 100\% & 0 & $11.7\times$ & 95.6\% & 73.3\% & 68.9\% & 72.2\% & 68.9\% & 96.7\% & $+26.6\%$ \\
    \midrule
    \rowcolor{tblgroup}
    \multicolumn{11}{l}{\textit{Block 3: Pooled (Astra + Neon, $N=10$, $90/90$ Pass@1)}} \\
    Default & 10\% & 131 & $6.6\times$ & 63.3\% & 72.8\% & 66.7\% & 72.8\% & 62.8\% & 70.0\% & $+0.0\%$ \\
    +Area & 0\% & 156 & $5.9\times$ & 65.0\% & 72.2\% & 67.2\% & 72.8\% & 69.4\% & 73.9\% & $-14.8\%$ \\
    +Vis & 10\% & 136 & $5.0\times$ & 66.7\% & 72.2\% & 65.0\% & 70.6\% & 65.0\% & 71.1\% & $-5.7\%$ \\
    +Guide & 60\% & 0 & $12.0\times$ & 89.4\% & 72.8\% & 64.4\% & 72.8\% & 68.3\% & 87.8\% & $+20.6\%$ \\
    +Guide+Vis & 60\% & 0 & $9.0\times$ & 92.8\% & 71.7\% & 65.6\% & 72.8\% & 67.8\% & 90.6\% & $+9.3\%$ \\
    +Diag & 70\% & 0 & $10.9\times$ & 91.1\% & 72.2\% & 69.4\% & 72.8\% & 68.3\% & 92.8\% & $+26.0\%$ \\
    +Diag+Vis & 70\% & 0 & $10.7\times$ & 91.1\% & 72.8\% & 68.3\% & 72.8\% & 59.4\% & 86.1\% & $+3.1\%$ \\
    +Diag+Guide & 90\% & 0 & $7.3\times$ & 96.1\% & 71.7\% & 69.4\% & 72.8\% & 68.3\% & 96.7\% & $+23.5\%$ \\
    +Diag+Guide+Vis & 90\% & 0 & $11.0\times$ & 95.6\% & 73.3\% & 68.9\% & 72.8\% & 68.9\% & 96.7\% & $+31.4\%$ \\
    \bottomrule
  \end{tabular*}
\end{table}

\clearpage
\subsection{Blinded Interactive VLM Audit and Stopping-Time Analysis}
\label{app:vlm_stopping}
Table~\ref{tab:vlm_blind} details our blinded interactive five-way VLM visual audit across all eight intervention circuits ($n = 64$ rankings: $8$ circuits $\times$ $2$ model suites $\times$ $4$ Table~\ref{tab:main} judges, $1{,}032$ zoom/layer-filter calls, $1{,}023$ custom views, $0$ harness violations) without a physical checklist. Each judge (GPT-6.2-Astra, GPT-6.2-Sol, Gemini-4-Neon, DeepSeek-V4.1-Flash-1017) ranks anonymous, seed-shuffled layouts (Default, +Vis, +Guide, +Guide+Vis, and human experts; $4$ four-way rankings on Neon bandgap where +Guide+Vis timed out, and $60$ five-way rankings).

\begin{table}[!htb]
  \centering
  \scriptsize
  \setlength{\tabcolsep}{5.2pt}
  \renewcommand{\arraystretch}{1.06}
  \caption{\textbf{Blinded interactive five-way VLM visual audit across all eight intervention circuits ($n = 64$ rankings)} supporting Figure~\ref{fig:ablation_bars}b and Section~\ref{sec:mitigations_vis}. Lower mean rank (MR) indicates higher visual preference; \legbest{} and \legsecond{} are highlighted on pooled and Stress-Win\% columns.}
  \label{tab:vlm_blind}
  \begin{tabular*}{\textwidth}{@{\extracolsep{\fill}}l ccc | cccc | r@{}}
    \toprule
    & \multicolumn{3}{c|}{\textbf{Pooled ($n=64$)}} & \multicolumn{4}{c|}{\textbf{Per-Judge Mean Rank (MR $\downarrow$)}} & \textbf{8-Circuit} \\
    \cmidrule(lr){2-4}\cmidrule(lr){5-8}
    \textbf{Layout Setting} & \textbf{\#1\% $\uparrow$} & \textbf{MR $\downarrow$} & \textbf{Last\% $\downarrow$} & \textbf{Astra} & \textbf{Sol} & \textbf{Neon} & \textbf{DeepSeek} & \textbf{Stress-Win\%} \\
    \midrule
    Default & 14.1\% & 2.97 & 9.4\% & 2.69 & 3.00 & 3.19 & 3.00 & 72.9\% \\
    +Vis & \best{25.0\%} & \second{2.67} & 17.2\% & 2.69 & 2.31 & 3.19 & 2.50 & 76.0\% \\
    +Guide & \second{23.4\%} & \best{2.59} & \second{7.8\%} & 2.75 & 2.50 & 2.38 & 2.75 & \second{89.2\%} \\
    +Guide+Vis$^*$ & 21.9\% (23.3\%) & 2.82 & \best{6.3\%} (6.7\%) & 3.00 & 2.93 & 2.67 & 2.67 & 86.5\% (92.2\%) \\
    \textbf{Human Experts} & 15.6\% & 3.81 & 59.4\% & 3.75 & 4.12 & 3.44 & 3.94 & \textbf{\best{97.9\%}} \\
    \bottomrule
  \end{tabular*}
  \vspace{2pt}
  {\raggedright\scriptsize $^*$Evaluated on the $15/16$ completed packets ($n = 60$ rankings for MR; $\#1\%$ and Last\% normalized over all $64$ rankings [$16$ packets $\times$ $4$ judges], with completed-only $\#1\%$ $23.3\%$ [$14/60$], Last\% $6.7\%$ [$4/60$], and Stress-Win\% $92.2\%$ parenthesized). Across all $64$ runs, $93.8\%$ ($60/64$) spontaneously filtered both via and well/tap layers ($61/64$, $95.3\%$ each; $0$ harness violations), yet all $4/4$ judges ranked human experts last most often: GPT-6.2-Astra Last $62.5\%$, GPT-6.2-Sol $68.8\%$, Gemini-4-Neon $50.0\%$, DeepSeek-V4.1-Flash-1017 $56.3\%$ (Astra+Neon judge subset, $n=32$: MR $3.59$, Last $56.3\%$). \par}
\end{table}

\begin{figure}[!htb]
  \centering
  \vspace{2pt}
  \includegraphics[width=0.86\textwidth]{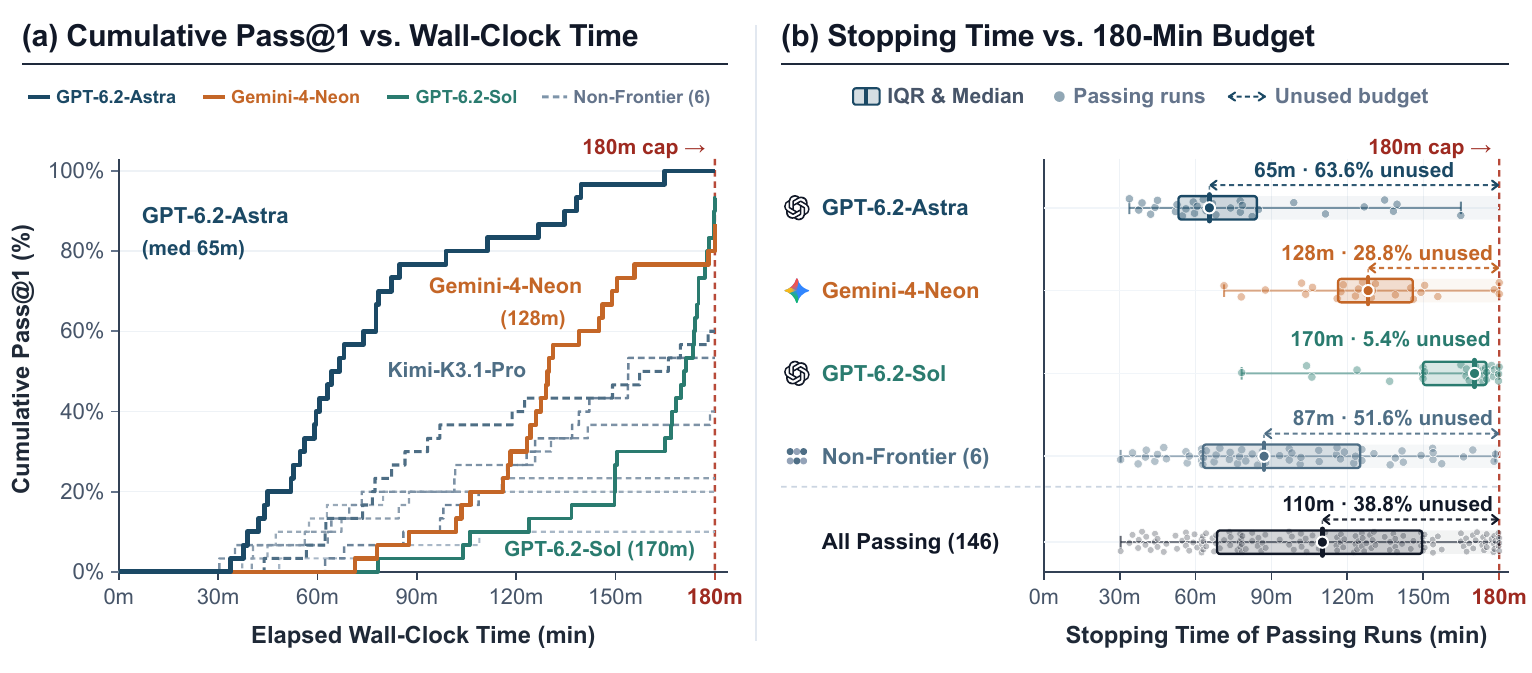}
  \vspace{-4pt}
  \caption{\textbf{Wall-clock Pass@1 progression and stopping-time distributions across Default runs.} \textbf{(a)} Cumulative Stage-1 Pass@1 out of $30$ circuits per model across all nine models over the $180\,\mathrm{min}$ agent execution budget. \textbf{(b)} Agent-phase stopping times across all $146$ Stage-1-passing runs (boxes: interquartile range [IQR] and median): passing runs finish at a median of $110\,\mathrm{min}$ elapsed, leaving $70\,\mathrm{min}$ ($38.8\%$) of the budget unused, led by GPT-6.2-Astra ($65\,\mathrm{min}$, $63.6\%$ unused), non-frontier survivors ($87\,\mathrm{min}$, $51.6\%$ unused), and Gemini-4-Neon ($128\,\mathrm{min}$, $28.8\%$ unused, $2$ runs at $180\,\mathrm{min}$), whereas GPT-6.2-Sol uses most of the budget ($170\,\mathrm{min}$ median, $5.4\%$ unused, max $179.9\,\mathrm{min}$, $0$ timeouts).}
  \label{fig:time_early_stopping}
\end{figure}

Finally, Figure~\ref{fig:time_early_stopping} reports cumulative Stage-1 Pass@1 progression across all $270$ Default runs and stopping-time distributions for the $146$ passing runs, illustrating that early stopping after passing basic verification, rather than wall-clock timeout pressure, is consistent with omitted physical margins on most passing runs (Section~\ref{sec:failure_early_stop}).

\end{document}